\documentclass[lettersize,journal]{IEEEtran}
\usepackage{amsmath,amsfonts}
\usepackage{algorithmic}
\usepackage{algorithm}
\usepackage{array}
\usepackage[caption=false,font=normalsize,labelfont=sf,textfont=sf]{subfig}
\usepackage{textcomp}
\usepackage{stfloats}
\usepackage{url}
\usepackage{verbatim}
\usepackage{graphicx}
\usepackage{cite}
\usepackage[english]{babel}
\usepackage[autostyle]{csquotes}
\usepackage{hyperref}
\usepackage{academicons}
\usepackage{svg}
\newcommand{\orcid}[1]{\href{https://orcid.org/#1}{\includegraphics[width=8pt]{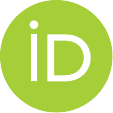}}}
\usepackage{xcolor}
\usepackage{tabularx}
\usepackage{booktabs}
\usepackage{longtable}
\usepackage{colortbl}

\usepackage{multirow}
\usepackage{makecell}
\hypersetup{colorlinks=true,linkcolor=black,filecolor=black,urlcolor=black,citecolor=black} 

\newcommand{\new}[1]{\textcolor{black}{#1}}
\def\BibTeX{{\rm B\kern-.05em{\sc i\kern-.025em b}\kern-.08em
    T\kern-.1667em\lower.7ex\hbox{E}\kern-.125emX}}
\usepackage{balance}
\begin{document}

\title{Breaking Data Bottlenecks in Hyperspectral Remote Sensing: The OFA-HSI Dataset
}

\author{Sirui Wang\textsuperscript{\rm 1}\orcid{0009-0007-0615-3904}, Jiang He\textsuperscript{\rm 1,2}\orcid{0000-0002-0296-8395}, Zhenghang Yuan\textsuperscript{\rm 1}\orcid{0009-0001-1889-0780}, Shanwen Wang\textsuperscript{\rm 3}\orcid{0000-0001-9627-7474}, Xin Sun\textsuperscript{\rm 3}\orcid{0000-0003-1870-9037}, and Xiao Xiang Zhu\textsuperscript{\rm 1,2}$^*$\orcid{0000-0001-5530-3613} 
 {
    \textsuperscript{\rm 1}Technical University of Munich, Arcisstraße 21, 80333 Munich, Germany\\
    \textsuperscript{\rm 2}Munich Center for Machine Learning, 80333 Munich, Germany, 
    \textsuperscript{\rm 3} City University of Macau\\

}
\thanks{*\textit{Corresponding author: Xiaoxiang Zhu.}}}

\markboth{IEEE Geoscience and Remote Sensing Magazine,~Vol.~00, No.~0, March~2026}%
{Shell \MakeLowercase{\textit{et al.}}: A Sample Article Using IEEEtran.cls for IEEE Journals}


\maketitle

\begin{abstract}

Hyperspectral remote sensing offers significant potential for Earth observation (EO). Its development remains constrained by long-standing data limitations. Existing benchmark datasets are typically small and geographically restricted, while large-scale hyperspectral archives often lack reliable annotations and multimodal alignment. These limitations become increasingly critical in the era of foundation models (FMs), which rely on large-scale, diverse data for pre-training. Moreover, emerging multimodal and conditional generative paradigms further require structured semantic and language-level signals.

This paper reviews the evolution of hyperspectral datasets and foundation models, identifying key data bottlenecks that limit current research. We argue that the lack of large-scale multimodal hyperspectral datasets remains a fundamental barrier. To address this issue, we propose the One-for-All Hyperspectral Image dataset (OFA-HSI), which integrates multi-resolution hyperspectral imagery, multispectral imagery (MSI), land-cover annotations, and text-based descriptions across diverse regions. OFA-HSI provides a unified data infrastructure for hyperspectral learning and supports the development of general-purpose models for pre-training foundation models. We further establish a benchmarking framework to evaluate hyperspectral foundation models on multiple tasks. OFA-HSI is designed not merely as a hyperspectral archive but as a reusable data infrastructure connecting pretraining, adaptation, and downstream evaluation. \new{The dataset (except EnMAP) and code} will be publicly shared at \href{https://github.com/zhu-xlab/OFA-HSI}{[https://github.com/zhu-xlab/OFA-HSI]}.
\end{abstract}


\section{Introduction}
Hyperspectral images (HSIs) provide a unique view of Earth's surface by capturing a contiguous spectral profile, enabling detailed characterization of materials and land-cover types. By revealing spectral signatures that are invisible to multispectral imagery, hyperspectral sensing supports a wide range of Earth observation applications, including vegetation monitoring, crop classification, mineral exploration, and environmental assessment. Despite these advantages, hyperspectral data have remained limited in scale.

Recent advances in large-scale machine learning (ML) have introduced new opportunities for Earth observation. Foundation models and multimodal learning frameworks aim to extract shared representations across sensors and tasks, thereby driving demand for large-scale, multimodal datasets. The development of foundation models is fundamentally limited by the lack of suitable training data. This mismatch has become particularly evident in hyperspectral remote sensing, where the richness of spectral information contrasts with the scarcity of standardized, large-scale training resources.

Existing hyperspectral datasets are typically small, geographically restricted, or limited to a single sensing modality. They are not standardized with respect to band numbers, spatial resolution, spectral coverage, temporal sampling, or benchmark design. Many classical datasets were designed for specific supervised tasks \cite{cherif2026greenhyperspectra}, such as land-cover classification or target detection, rather than for large-scale self-supervised pretraining. As a result, they cannot fully support the training of models capable of learning transferable spectral-spatial representations across diverse sensors, environments, and downstream tasks.

New satellite missions increasingly include global coverage, multi-temporal observations, multiple hyperspectral sensors, and auxiliary modalities such as multispectral imagery, synthetic aperture radar (SAR), and digital elevation model (DEM). As a result, recent datasets indicate a shift from small task-specific benchmarks toward large-scale pretraining-oriented hyperspectral corpora. This evolution reflects a broader transition in the field from dataset construction for isolated tasks to dataset construction as infrastructure for foundation models. However, most of them are still built around a single sensor, a fixed spatial resolution, or a limited set of tasks. As a result, they provide more HSI samples but only limited supervision for learning relationships across sensors, resolutions, semantics, and tasks.

A similar trend can be observed in hyperspectral foundation models. Early models mainly relied on fixed sensor configurations and task-specific supervised learning. In contrast, recent models increasingly adopt self-supervised objectives, such as masked reconstruction \cite{jeong2025HyperspectralMAE}, latent prediction, or teacher-student distillation. These developments suggest that the central challenge is no longer only how to improve performance on a single benchmark, but how to build scalable models and datasets that can generalize across sensors, regions, resolutions, and tasks. Hyperspectral foundation models require more than a large data volume. They need multi-level correspondences that can be jointly learned, including links between low- and high-resolution HSI, multispectral observations, land-cover labels, and natural-language descriptions \cite{yuan2025chatearthnet}. Such aligned relationships are essential for learning representations that can transfer across sensing conditions and downstream applications.

In this work, we argue that the next stage of hyperspectral remote sensing requires more unified, large-scale datasets designed specifically for both pretraining and benchmarking. OFA-HSI addresses this limitation through five geographically and temporally aligned modalities. These modalities provide complementary spectral, spatial, and semantic information and can be flexibly combined according to different learning objectives. Their compositional design naturally supports one-for-all learning, where the same data infrastructure can be used for cross-modal learning and enables consistent representation learning across diverse tasks. By providing a unified data infrastructure, the proposed dataset aims to support next-generation hyperspectral foundation models and vision–language modeling (VLM). 
\begin{figure*}[t]
	\centering
	\includegraphics[width=1\linewidth]{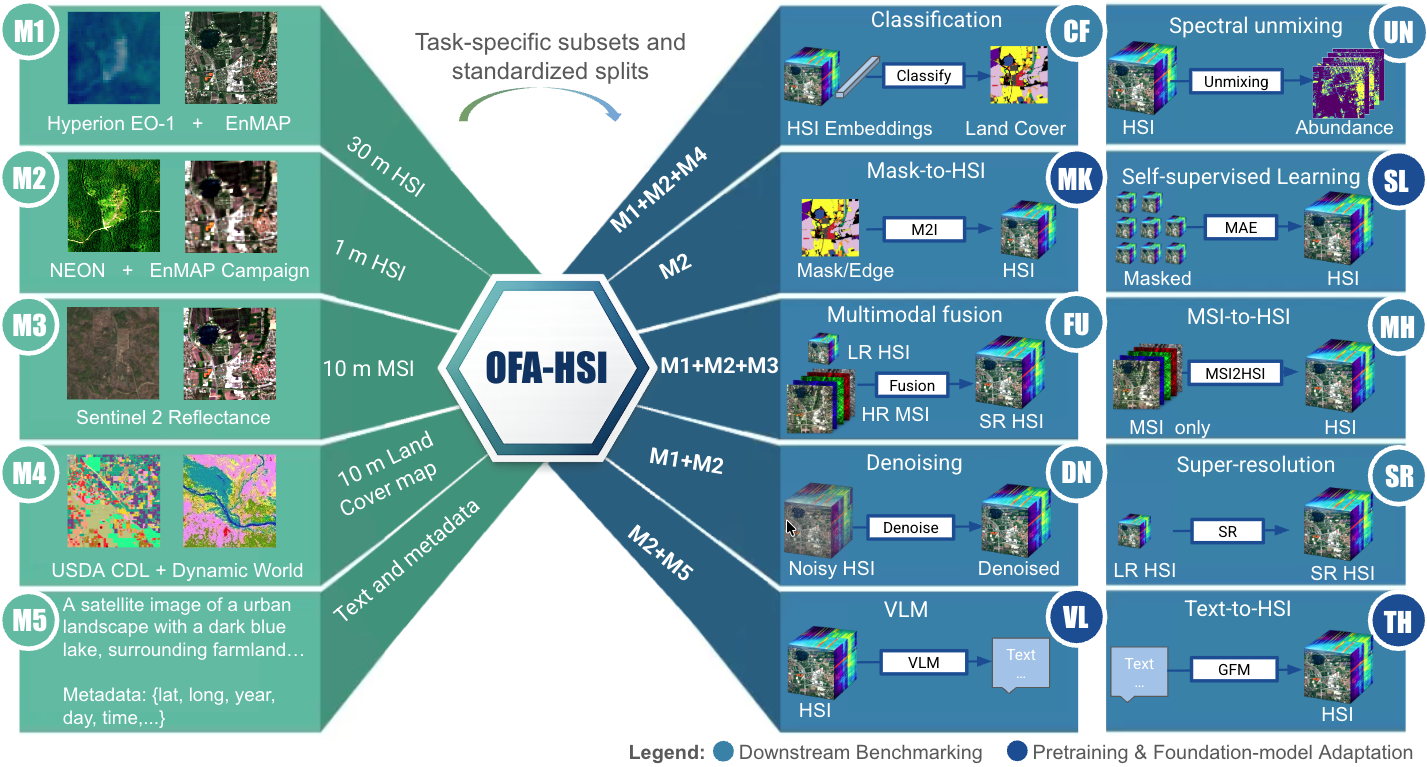}
	\caption{OFA-HSI: A Unified Multimodal Dataset for Hyperspectral Learning}
	\label{fig:ofa_hsi}
\end{figure*}

\section{Comparison with Existing Work}
Existing studies in hyperspectral remote sensing primarily focus on algorithmic surveys or hyperspectral applications \cite{BHARGAVA2024e33208review,van2012multireview} rather than on data infrastructure. Many review articles summarize advances in hyperspectral classification or feature extraction, while assuming the availability of a few standard benchmark datasets. In contrast, this work focuses on the limitations of existing datasets and discusses hyperspectral research from a data-centric perspective.

Existing hyperspectral datasets are designed for specific tasks, either limited to a specific region of interest or to a specific modality. In contrast, the proposed OFA-HSI dataset is primarily designed for foundation model pre-training, providing large-scale, high-resolution, and aligned multimodal data within a unified framework. In addition to supporting self-supervised learning (SSL), the dataset incorporates structured semantic annotations and textual prompts to enable multimodal alignment and conditional modeling. It also provides a standardized setting for benchmarking across multiple tasks.

More importantly, most existing studies are conducted within the traditional hyperspectral deep learning paradigm. This work instead discusses hyperspectral remote sensing in the era of foundation models, highlighting the new challenges and opportunities introduced by large-scale AI architectures and the need for datasets that support multimodal and multi-task learning. The framework of OFA-HSI is shown in Figure \ref{fig:ofa_hsi}. The main contributions of this work are summarized as follows:

\begin{itemize}

\item A systematic overview of existing datasets and large-scale learning frameworks is provided to highlight key challenges for hyperspectral image analysis. We analyze the current bottlenecks in hyperspectral remote sensing and discuss their implications for the development of hyperspectral foundation models. 

\item We introduce OFA-HSI, a new large-scale multimodal hyperspectral dataset that integrates 13 billion pixels of remote sensing imagery. It includes 12.4 billion pixels of high-resolution airborne hyperspectral data (HR-HSI), 13 million pixels of low-resolution spaceborne hyperspectral data (LR-HSI), 124 million pixels of multispectral observations (MSI), land use and land cover (LULC), and text-based scene descriptions across geographically diverse sites. Such a dataset enables a wide range of tasks across hyperspectral remote sensing.

\item We establish reference benchmarks based on OFA-HSI to evaluate hyperspectral models across multiple tasks, including classification, hyperspectral–multispectral fusion, image enhancement, and hyperspectral generation. A dedicated training-testing split and quantitative metric evaluation enable systematic comparisons of large-scale hyperspectral models and provide a standardized evaluation protocol for future research.

\end{itemize}

\section{Hyperspectral Remote Sensing Bottlenecks in Foundation Model Era}

\subsection{A Review of Hyperspectral Datasets and Sensors.}
We review existing hyperspectral datasets, including commonly used benchmark scenes, airborne campaigns, satellite archives, and ground-truth labels. Summary tables \ref{tab:hyperspectral_datasets_part1} and \ref{tab:hyperspectral_datasets_part2} report key attributes, including dataset size, geographic coverage, sensing modality, temporal span, annotation type, and data accessibility.

A review of recent hyperspectral datasets reveals several key trends in the field's evolution. Dataset development is driving the transition of hyperspectral imaging large models from small-scale, task-specific applications toward large-scale, multi-sensor, variable-spectrum, and general-purpose pre-training. 

Datasets are shifting from small-scale benchmarks to large-scale pre-training corpora. Early or traditional datasets, such as Indian Pines, were primarily designed as benchmarks or for specific tasks, typically featuring explicit labels like soil parameters, land-cover types, or captions. In contrast, the core trend over the past two years has been the emergence of unlabeled and weakly labeled large-scale HSI pre-training corpora, such as HySpecNet-11k \cite{fuchs2023hyspecnet11k} and HyperGlobal-450K \cite{wang2025hypersigma}. This indicates a gradual shift within the HSI field toward multimodal large models, in which the prevailing approach first constructs large-scale, diverse, and standardized datasets, then pre-trains foundation models. 

Sensor sources are evolving from single airborne or satellite platforms to multi-source spatial hyperspectral systems. Traditional benchmarks often relied on data from a single sensor or region. Newer pre-training datasets place a distinct emphasis on multi-sensor fusion. For instance, compared to the earlier single-modal SpectralEarth \cite{braham2024spectralearthtraininghyperspectralfoundation} dataset, SpectralEarth-MM \cite{braham2026spectralearthfm} integrates data from EnMAP, EMIT, and DESIS, as well as Sentinel-2, Landsat, Sentinel-1, and land surface temperature (LST). This demonstrates that future HSI datasets must move beyond single-sensor coverage to address challenges such as cross-sensor spectral shifts, spatial resolution variations, and differences in data quality. 

Task types are expanding from classification to generation, multimodal tasks, and evaluation-oriented benchmarks \cite{yuan2026chatearthbench}. While traditional HSI datasets primarily supported tasks like land-cover classification, segmentation, and detection, recent datasets have introduced a wide range of new Earth observation tasks. Many of these are linked to large models, such as the captioning and vision-language capabilities found in HyperCap \cite{das2026hypercap}, or involve large-scale regression tasks, exemplified by: HyperFM250K \cite{tushar2026hyperfm}, designed for cloud property regression; Green Hyper Spectra \cite{cherif2026greenhyperspectra}, designed for vegetation trait estimation. 

At the same time, several datasets serve a dual role: they provide large volumes of unlabeled hyperspectral data for representation learning while also supporting downstream evaluation through labels, paired modalities, or benchmark tasks. These developments signal a transformation of HSI datasets from simple classification or segmentation resources into foundational infrastructure for the training and evaluation of large models.
\definecolor{benchYellow}{HTML}{FFF2CC}
\definecolor{pretrainGreen}{HTML}{D9EAD3}
\definecolor{dualBlue}{HTML}{CFE2F3}

\begin{table*}[h!]
\centering
\setlength{\tabcolsep}{2.5pt}
\renewcommand{\arraystretch}{1.15}
\caption{\new{Overview of representative large-scale hyperspectral remote-sensing datasets and HSI-oriented benchmarks, grouped by their primary use: benchmark-oriented, pretraining-oriented, or dual-use. Part I.}}
\begin{tabular}{p{1.2cm}p{0.5cm}p{2.5cm}p{2.8cm}p{1.5cm}p{1.5cm}p{2.0cm}p{1.5cm}p{1.5cm}p{1.5cm}}
\hline\hline
\textbf{Name} & \textbf{Year} & \textbf{Hyperspectral} & \textbf{Other modality and labels} & \textbf{Patch size} & \textbf{Scale} & \textbf{Bands} & \textbf{HSI Spatial resolution} & \textbf{Geographic diversity} & \textbf{Temporal diversity} \\

\hline

\rowcolor{benchYellow}
MDAS \cite{mdashu2023}& 2023 & HySpex & DLR 3K digital surface model (DSM), Sentinel-1, Sentinel-2, OpenStreetMap (OSM) & 6232 $\times$ 4036 & 1 sample & 242 bands over 400--2500 nm & 2.5 m HSI; 2.5--30 m across modalities & Germany & 2018.5.7 \\

\rowcolor{benchYellow}
HOD3K \cite{he2023objectHOD3K}& 2023 & XIMEA snapshot VIS camera & Horizontal bounding boxes for object detection & 512 $\times$ 256 & 3,242 samples & 16 bands over 470--620 nm & Ground-scene HSI dataset & Limited & Limited \\

\rowcolor{benchYellow}
HYPER VIEW \cite{HYPERVIEW}& 2022/24 & HySpex (2021.3.3) & Soil parameters & around 60 $\times$ 60 & 2,886 samples & 150 bands over 462--942 nm & 2 m & Poland & March 2021 \\

\rowcolor{benchYellow}
Toulouse \cite{Toulouse}& 2024 & Airborne AisaFENIX 1K hyperspectral camera & Sparse pixel-level land-cover labels & No fixed patch size & $>$380,000 samples & 310 bands over 400--2500 nm & 1 m & Toulouse, France & June 2021 \\

\rowcolor{benchYellow}
Green Hyper Spectra \cite{cherif2026greenhyperspectra}& 2025 & AVIRIS, AVIRIS-NG, NEON AOP, AisaFENIX, HySpex, Hyperion, PRISMA, EnMAP, and EMIT & Vegetation trait measurements & Point-based spectra / vector samples & 152,827 samples & 1,721 spectral features over 400--2450 nm & Sample points & Global & 1992--2024 \\

\rowcolor{benchYellow}
OHID-FF \cite{mani2025OHID-FF}& 2025 & Zhuhai-1 Orbita Hyperspectral Satellite (OHS) & Binary image-level fire/non-fire label & 512 $\times$ 512 & 1,197 samples & 32 bands over 400--1000 nm & 10 m & 22 locations in Australia & Limited \\

\rowcolor{benchYellow}
HyperCap \cite{das2026hypercap}& 2025 & Botswana, Houston13, Indian Pines, and Kennedy Space Center / KSC & Text captions, original land-cover class labels & 1 $\times$ 1 pixel-wise & 21,237 samples & Indian Pines: 200 bands; KSC: 176 bands; Botswana: 145 bands; Houston13: 48 bands & Indian Pines $\sim$20 m, KSC 18 m, Botswana 30 m, Houston13 2.5 m & Limited & Limited \\

\rowcolor{benchYellow}
H2Crop \cite{li2026H2Crop}& 2025 & EnMAP & Sentinel-2 monthly multispectral time series, hierarchical crop labels & 64 $\times$ 64 & 16,344 samples & 218 selected bands over 420--2450 nm & 30 m & France agricultural regions & 2022--2023 growing seasons \\

\rowcolor{benchYellow}
HM-Bench \cite{zhang2026hmBench}& 2026 & 20 public HSI datasets, sourced from satellite, airborne, and planetary sensors & Question-answer labels for multimodal large language model (MLLM) evaluation & No single fixed patch size & 2,178 HSI samples; 19,337 QA pairs & 102--440 bands over 0.364 $\mu$m to 3.8 $\mu$m & 0.043 m to 30 m & Multi-site & Limited \\

\rowcolor{benchYellow}
Hyper Image Net \cite{zeng2026hyperimagenet} & 2026 & AVIRIS-Classic and AVIRIS-NG & Pixel-level semantic labels and object-level instance masks; 138 fine-grained land-cover classes & Not reported & 26,084 samples & 224 bands over 380--2510 nm & 0.5--5.0 m & Multiple regions; spatially disjoint benchmark & 2009--2023 \\

\rowcolor{pretrainGreen}
HySpec Net-11k \cite{fuchs2023hyspecnet11k}& 2023 & EnMAP & Unlabeled & 128 $\times$ 128 & 11,483 samples & 224 raw / 202 usable bands over 420--2450 nm & 30 m & Spatially disjoint & Limited \\

\rowcolor{pretrainGreen}
Hyper Global-450K \cite{wang2025hypersigma}& 2024 & EO-1 Hyperion, GF-5B & Unlabeled & 64 $\times$ 64 & 447,072 samples & EO-1 175 bands / GF-5B 150 VNIR bands & 30 m & Global EO-1 coverage + China-focused GF-5B & EO-1: 2011--2017; GF-5B limited \\

\rowcolor{pretrainGreen}
Hyper-400K \cite{ji2026specaware}& 2025 & AVIRIS & Unlabeled & 256 $\times$ 256 & 400,994 samples & 100 bands over 380--2510 nm & 0.2--19.1 m & Mostly North America & 2006--2025 \\

\rowcolor{pretrainGreen}
Spectral Earth-MM \cite{braham2026spectralearthfm}& 2026 & EnMAP, EMIT, DESIS & Sentinel-2 MSI, Landsat-8/9 optical imagery, Landsat LST, Sentinel-1 SAR & No fixed patch size & Approx. 2M locations; 25M samples & Sensor-specific HSI spectral coverage over 0.38--2.5 $\mu$m & EnMAP 30 m; DESIS 30 m; EMIT 60 m & Global & Multi-temporal where available \\

\rowcolor{dualBlue}
Chrono Earth-492K \cite{si2026chronoearth492klargescalelong}& 2026 & EO-1 Hyperion & Unlabeled; ChronoEarth-Benchmark labels from six open-source geospatial products & 128 $\times$ 128 & 492,354 samples; 185,398 global locations & 155 bands over 447--2365 nm & 30 m & Global & 2001--2017 \\

\hline\hline
\end{tabular}

\vspace{1mm}
{\footnotesize
\textit{Note:}
\colorbox{benchYellow}{\strut\hspace{0.8em}} denotes benchmark or task-oriented datasets;
\colorbox{pretrainGreen}{\strut\hspace{0.8em}} denotes pretraining-oriented large-scale datasets;
\colorbox{dualBlue}{\strut\hspace{0.8em}} denotes dual-use datasets that support both pretraining and downstream benchmarking.
\par}

\label{tab:hyperspectral_datasets_part1}
\end{table*}

\begin{table*}[h!]
\centering
\setlength{\tabcolsep}{2.5pt}
\renewcommand{\arraystretch}{1.15}
\caption{\new{Overview of representative large-scale hyperspectral remote-sensing datasets and HSI-oriented benchmarks, grouped by their primary use: benchmark-oriented, pretraining-oriented, or dual-use. Part II.}}
\begin{tabular}{p{1.2cm}p{0.5cm}p{2.5cm}p{2.8cm}p{1.5cm}p{1.5cm}p{2.0cm}p{1.5cm}p{1.5cm}p{1.5cm}}
\hline\hline
\textbf{Name} & \textbf{Year} & \textbf{Hyperspectral} & \textbf{Other modality and labels} & \textbf{Patch size} & \textbf{Scale} & \textbf{Bands} & \textbf{HSI Spatial resolution} & \textbf{Geographic diversity} & \textbf{Temporal diversity} \\

\hline

\rowcolor{dualBlue}
Spectral Earth \cite{braham2024spectralearthtraininghyperspectralfoundation}& 2024 & EnMAP (2022--2024) & CORINE, Cropland Data Layer, land-cover NLCD (2022--2023) & 128 $\times$ 128 pixels & 538,974 samples & 202 bands over 420--2450 nm & 30 m & Global & Multi-temporal \\

\rowcolor{dualBlue}
HyperSeg \cite{li2025hyperfreechanneladaptivetuningfreefoundation}& 2025 & AVIRIS & fMoW and SpaceNet, automatically generated segmentation masks & 512 $\times$ 512 & Nearly 50,000 samples & 224 bands over 400--2500 nm & 0.6--5.0 m & Spatially disjoint & Limited \\

\rowcolor{dualBlue}
HyperFM 250K \cite{tushar2026hyperfm}& 2026 & NASA PACE Ocean Color Instrument / PACE-OCI & Pixel-level atmospheric/cloud labels & 96 $\times$ 96 & 253,104 samples & 291 bands over blue 314--605 nm, red 600--895 nm, SWIR 940--2258 nm & $\sim$1.2 km & Global & May 2024--April 2025 \\

\hline\hline
\end{tabular}

\vspace{1mm}
{\footnotesize
\textit{Note:}
\colorbox{benchYellow}{\strut\hspace{0.8em}} denotes benchmark or task-oriented datasets;
\colorbox{pretrainGreen}{\strut\hspace{0.8em}} denotes pretraining-oriented large-scale datasets;
\colorbox{dualBlue}{\strut\hspace{0.8em}} denotes dual-use datasets that support both pretraining and downstream benchmarking.
\par}

\label{tab:hyperspectral_datasets_part2}
\end{table*}

\subsection{Data and Observation Bottlenecks.}
The trade-off among spectral, spatial, and temporal resolutions is a fundamental limitation of hyperspectral systems. Our analysis highlights the following bottlenecks:

Low spatial resolution: Hyperspectral sensors require narrow spectral bandwidths, and high spectral resolution constrains spatial resolution. As a result, HSIs typically have low spatial resolution, with mixed pixels and noisy bands. Satellite missions such as EnMAP \cite{EnMAP}, EO-1 Hyperion \cite{EROS2023Hyperion}, and DESIS all operate at approximately 30\,m resolution. Furthermore, there is a vast disparity in resolution between airborne and spaceborne hyperspectral data. Few datasets provide airborne-spaceborne pairs that would allow models to address scale differences.

Limited scale: Hyperspectral systems involve complex hardware, large data volumes, and high acquisition costs, limiting the number of satellites and the cost of airborne data. Widely used benchmarks such as Indian Pines, Pavia University, and Houston contain only a few hundred to a few thousand pixels. Other datasets, such as MDAS~\cite{mdashu2023}, provide multimodal data but are restricted to a single city.

Insufficient ground-truth labels: Reliable annotations for satellite hyperspectral data are often unavailable. Observations from dataset tables reveal a pattern: the larger the dataset, the more likely it is to be unlabeled or weakly labeled. Conversely, the finer the label granularity, the smaller the dataset. This implies that large-scale HSI models naturally rely on paradigms such as masked auto-encoder (MAE) \cite{jeong2025HyperspectralMAE}, JEPA \cite{braham2026spectralearthfm}, DINO \cite{oquab2024dinov2}, SSL, weakly supervised learning, and automated labeling, rather than fully supervised training. Furthermore, many datasets rely on labels derived from manual interpretation or low-precision maps, introducing uncertainty and affecting evaluation for classification, unmixing, and detection tasks.

Lack of multimodal alignment: Foundation models require large-scale, multimodal datasets, yet hyperspectral data remain fragmented. Cross-modal tasks, such as generating hyperspectral imagery from multispectral, RGB, or textual inputs, require aligned datasets that are largely unavailable. Existing datasets, including SpectralEarth~\cite{braham2024spectralearthtraininghyperspectralfoundation}, HyperFree~\cite{li2025hyperfreechanneladaptivetuningfreefoundation}, and HySpecNet-11k~\cite{fuchs2023hyspecnet11k}, provide large hyperspectral archives but lack multimodal alignment and unified semantic annotations.

Lack of standardized frameworks: Existing datasets and archives differ in acquisition time, geographic coverage, spatial resolution, and spectral configuration. Many datasets cover the 400–2500 nm range, but the number of available spectral bands varies significantly across different sensors. Semantic annotations are also inconsistent, making it difficult to construct large, consistent training datasets.

\subsection{A Review of Hyperspectral Foundation Models.}
We summarize recent hyperspectral foundation models and large-scale pretraining frameworks, including their learning tasks, pretraining datasets, architectures, and model sizes in Table \ref{tab:hyperspectral_foundation_models}. Foundation models in Earth observation have demonstrated strong potential to improve generalization and enable unified multi-task learning, but their development in hyperspectral remote sensing remains constrained by data limitations.

The dominant pre-training paradigm remains MAE or self-supervised learning. Large-scale HSI models are currently in a phase driven by self-supervised pre-training. The reason is clear: while labeled large-scale HSI data is scarce, the volume of unlabeled imagery is rapidly growing, making masked reconstruction the most practical approach. However, new directions are emerging, such as teacher-student self-distillation, JEPA-style latent prediction, and generative pre-training, indicating that large-scale HSI models are moving beyond a single path toward a wider range of possibilities.

Backbones are shifting from standard vision transformers (ViTs) to spectral-aware or channel-adaptive architectures. Early models primarily relied on Transformer, ViT, or MAE backbones. Current models now incorporate modules specifically designed for the spectral structure of HSI, such as wavelength-conditioned dynamic patch embedding. This demonstrates that large-scale HSI models are no longer merely adapting RGB ViTs for multi-channel input. Instead, they are actively addressing HSI-specific challenges, such as spectral dimensionality, channel counts, sensor shifts, and wavelength alignment. Furthermore, an increasing number of models support flexible input regarding the number of spectral bands. In the future, a key competitive advantage for HSI foundation models will not simply be parameter count, but the ability to transfer knowledge across sensors, spectral bands, and spectral ranges.

Large-scale HSI models are diversifying. They no longer constitute a single category but have branched into specialized HSI foundation models, such as HSI-MAE \cite{Wang2024HSIMAE}, HyperSIGMA \cite{wang2025hypersigma}, HyperSL \cite{Kong2025hypersl}, SpecAware \cite{ji2026specaware}, and LESS ViT \cite{si2026lessvit}, which focus on HSI representation learning for tasks like classification, segmentation, change detection, object detection, anomaly detection, denoising, and unmixing. Generative HSI FMs, such as HSIGene \cite{pang2024hsigenefoundationmodelhyperspectral} and MS-to-HS pre-trained FMs \cite{gonzalez2025MS-to-HSpretrainedFM}, address tasks like generation, reconstruction, super-resolution, promptable segmentation, and adaptation. Additionally, there are general-purpose EO-HSI multimodal FMs, such as DOFA \cite{xiong2024neuralplasticityinspiredmultimodalfoundationdofa}, Panopticon \cite{waldmann2025panopticon}, and SpectralEarth FM \cite{braham2026spectralearthfm}, which integrate HSI into broader Earth observation multimodal frameworks rather than focusing solely on HSI.

Tasks are expanding from simple HSI classification to end-to-end HSI interpretation. Traditional deep learning for HSI primarily focused on land-cover classification. Large-scale models are increasingly covering a wider range of tasks, such as semantic segmentation, object detection, anomaly detection, change detection, unmixing, denoising, super-resolution, multispectral-to-hyperspectral reconstruction, cloud-property regression, controllable generation, and promptable segmentation. With the evolution of algorithmic techniques, the foundations of hyperspectral imaging (HSI) are shifting from classification-centric models to general-purpose spectral intelligence models.

\definecolor{fmYellow}{HTML}{FFF2CC}
\definecolor{fmGreen}{HTML}{D9EAD3}
\definecolor{fmBlue}{HTML}{CFE2F3}

\begin{table*}[h!]
\centering

\setlength{\tabcolsep}{2.5pt}
\renewcommand{\arraystretch}{1.15}
\caption{Overview of hyperspectral-specific and hyperspectral-inclusive foundation models, including publication venue, pretraining objective, backbone, spectral handling, training datasets, and downstream tasks.}
\begin{tabular}{p{1.5cm}p{1.2cm}p{1.8cm}p{3.0cm}p{2.0cm}p{3.0cm}p{4.5cm}}
\hline\hline
\textbf{Abbreviation} & \textbf{Publication} & \textbf{Pretraining objective} & \textbf{Backbone} & \textbf{Spectral handling} & \textbf{Datasets} & \textbf{Tasks} \\

\hline

\rowcolor{fmYellow}
Hyper Adapter \cite{wu2025HyperAdapter}& TGRS 2025 & HyperSIGMA-based SR adaptation & HyperSIGMA-based architecture, enhanced with 1) a spatial--spectral prior module, SSPM, and 2) an adapter module & Mostly fixed / sensor-specific & Pavia Center dataset, the Chikusei dataset, and the Houston dataset & Hyperspectral image super-resolution \\

\rowcolor{fmYellow}
MS-to-HS pretrained FM \cite{gonzalez2025MS-to-HSpretrainedFM}& IGARSS 2025 & MAE/SSL & Very small ViT based on MAE & Mostly fixed / sensor-specific & HLS-S30 $\rightarrow$ EMIT and Sentinel-2 $\rightarrow$ EnMAP & Multispectral-to-hyperspectral reconstruction \\

\rowcolor{fmGreen}
HSI-MAE \cite{Wang2024HSIMAE}& JSTARS 2024 & MAE/SSL & MAE with separate spatial/spectral encoders and fusion blocks & Mostly fixed / sensor-specific & HSIHybrid & Hyperspectral image classification / land-cover classification \\

\rowcolor{fmGreen}
Hyperspectral MAE \cite{jeong2025HyperspectralMAE}& arXiv 2025 & MAE/SSL & Transformer-based masked autoencoder & Spectral-aware but not fully channel-adaptive & EO-1 Hyperion and EnMAP & Hyperspectral land-cover classification \\

\rowcolor{fmGreen}
HyperSIGMA \cite{wang2025hypersigma}& TPAMI 2025 & MAE/SSL & SpatViT and SpecViT. Sparse Sampling Attention, SSA, and Spectral Enhancement Module, SEM. & Spectral-aware but not fully channel-adaptive & HyperGlobal-450K & HSI classification, hyperspectral target detection, hyperspectral anomaly detection, hyperspectral change detection, hyperspectral unmixing, HSI denoising \\

\rowcolor{fmGreen}
HyperSL \cite{Kong2025hypersl}& TGRS 2025 & MAE/SSL & SpectralSharedEncoder & Flexible spectral input & Over 300 million spectra from multiple sensors & HSI classification and HSI change detection \\

\rowcolor{fmGreen}
General Purpose Spectral FM \cite{laprade2025generalpurposefm}& arXiv 2025 & MAE/SSL & ViT-based MAE & Flexible spectral input & ImageNet, DriedFoods, CloudRadiance, Various, Wheat, HyTexiLa, LIB-HSI, BGU-ICVL, IllumNet, HSICityV2, HSIFoodIngr, EnMAP & Proximal spectral classification, remote-sensing classification \\

\rowcolor{fmGreen}
HyperFM \cite{tushar2026hyperfm}& CVPR 2026 Findings & SSL / spectral grouping pretraining & Group Embed module + Hypoformer blocks. & Mostly fixed / sensor-specific & HyperFM250K & Cloud-property regression tasks: Cloud Optical Thickness / COT, Cloud Effective Radius / CER, Cloud Water Path \\

\rowcolor{fmGreen}
SpecAware \cite{ji2026specaware}& ISPRS JPRS 2026 & MAE/SSL & ViT-Base MAE with meta-content aware module and HyperEmbedding hypernetwork & Flexible spectral input & Hyper-400K & Hyperspectral land-cover semantic segmentation, hyperspectral change detection, and hyperspectral scene classification \\

\rowcolor{fmGreen}
LESS ViT \cite{si2026lessvit}& arXiv 2026 & MAE/SSL & Low-rank Efficient Spatial--Spectral Vision Transformer & Flexible spectral input & SpectralEarth / EnMAP HSI & Segmentation and multi-label classification \\

\rowcolor{fmGreen}
HyperFree \cite{li2025hyperfreechanneladaptivetuningfreefoundation}& CVPR 2025 & Promptable / tuning-free HSI FM training & Segment Anything Model meta-architecture with a ViT backbone & Flexible / channel-adaptive & Hyper-Seg & Hyperspectral classification (HC), hyperspectral one-class classification (HOCC), hyperspectral target detection (HTD), hyperspectral anomaly detection (HAD), and hyperspectral change detection (HCD) \\

\rowcolor{fmGreen}
HSIGene \cite{pang2024hsigenefoundationmodelhyperspectral}& TPAMI 2026 & Supervised generative model, FM & Latent diffusion CRS-Diff, consisting of a VAE encoder, UNet, and ControlNet & Mostly fixed / sensor-specific & Xiongan, Chikusei, DFC2013, DFC2018, and Heihe. & Hyperspectral image synthesis / controllable HSI generation. HSI denoising and HSI super-resolution \\

\rowcolor{fmBlue}
Spectral Earth FM \cite{braham2026spectralearthfm}& arXiv 2026 & JEPA-style self-supervised latent prediction & Hierarchical transformer / Hiera-style multisensor architecture & HSI-aware heterogeneous spectral input & SpectralEarth-MM & 10 HSI dense prediction / segmentation-style benchmarks \\

\rowcolor{fmBlue}
DOFA \cite{xiong2024neuralplasticityinspiredmultimodalfoundationdofa}& arXiv 2024 & MAE/SSL & Vision Transformer backbone with a wavelength-conditioned dynamic patch embedding / dynamic decoder & Flexible / wavelength-conditioned & 11.5M images from five modalities/sensors: Sentinel-1, Sentinel-2, NAIP, Gaofen, and EnMAP & Image classification, semantic segmentation, object detection, and change detection / environmental mapping tasks \\

\rowcolor{fmBlue}
Panopticon \cite{waldmann2025panopticon}& CVPR 2025 W & Self-supervised DINOv2-style teacher--student self-distillation & ViT-B / DINOv2 backbone, modified with a cross-attention-over-channels patch embedding & Flexible / any-sensor & fMoW + fMoW-Sentinel, MMEarth, SatlasPretrain, and SpectralEarth & General EO classification, segmentation, and regression downstream tasks \\

\hline\hline
\end{tabular}

\vspace{1mm}
\footnotesize{
\textit{Note:} 
\colorbox{fmYellow}{\strut\hspace{0.8em}} denotes task-specific adaptation or reconstruction models; 
\colorbox{fmGreen}{\strut\hspace{0.8em}} denotes hyperspectral-specific or spectral foundation models; 
\colorbox{fmBlue}{\strut\hspace{0.8em}} denotes general Earth observation foundation models that include hyperspectral imagery as one modality.
}

\label{tab:hyperspectral_foundation_models}
\end{table*}
\subsection{Influence of Data Bottlenecks on Algorithms and Research Paradigms}

Limited supervision: Large-scale labeled hyperspectral data remain scarce, especially for fine-grained land-cover categories and pixel-level annotations. As a result, many methods rely on MAE pretraining~\cite{jeong2025HyperspectralMAE} to learn spectral-spatial representations from unlabeled data, followed by fine-tuning on small labeled datasets. This paradigm reduces the dependence on manual annotation, but its performance is still strongly affected by the scale and diversity of the available pretraining data.

Overfitting and limited generalization: The small number of labeled samples in commonly used benchmarks often leads to overfitting and unstable performance. Many methods are still being developed and evaluated on only a few scenes, limiting the evaluation of cross-region and cross-time generalization. Models that perform well on a specific benchmark may not maintain the same performance when applied to data collected from different locations, sensors, or acquisition periods.

Complex model design: Hyperspectral data contain hundreds of spectral bands, and some infrared (IR) bands can be noisy or have low signal quality. This increases the difficulty of extracting stable spectral features. Existing methods often use complex spectral-spatial architectures, specialized attention modules, or multi-branch networks to improve feature modeling. Such designs can increase training cost and make model development more dependent on dataset-specific settings.

Underexplored tasks: Tasks such as hyperspectral generation, multispectral-to-hyperspectral translation, hyperspectral vision-language modeling, and other cross-modal learning problems remain underexplored at scale. One major reason is the lack of large datasets with aligned hyperspectral, spatial, and semantic information. Multi-stage pipelines are therefore often used to compensate for missing paired data. While such pipelines are effective, they also show the need for datasets that can directly support end-to-end hyperspectral modeling across multiple tasks.

The above analysis suggests that a hyperspectral dataset for foundation-model research should satisfy four requirements: (1) sufficient scale and geographic diversity for pretraining;
(2) a common spectral representation across sensors;
(3) aligned observations across spatial resolutions and modalities; and
(4) semantic and language-level supervision for multimodal and generative learning. OFA-HSI is constructed in accordance with these requirements.

\section{A One-for-All Hyperspectral Dataset (OFA-HSI)}
\begin{table*}[t]
\centering
\setlength{\tabcolsep}{2.5pt}
\renewcommand{\arraystretch}{1.15}
\caption{\new{Supported and potentially enabled Earth observation tasks of hyperspectral datasets and benchmarks. A checkmark indicates that the dataset directly supports the corresponding task, while an asterisk denotes potential support that can be derived from available labels.}}
\begin{tabular}{p{1.6cm}p{0.5cm}p{0.55cm}p{0.5cm}p{1.55cm}p{0.5cm}p{1.6cm}p{1.25cm}p{1.5cm}p{0.8cm}p{1.15cm}p{1.35cm}p{1.35cm}p{1.35cm}}
\hline\hline
\textbf{EO Tasks} & \textbf{SSL} & \textbf{VLM} & \textbf{T2I} & \textbf{Classification} & \textbf{M2I} & \textbf{Segmentation} & \textbf{Object detection} & \textbf{Parameter regression} & \textbf{Fusion} & \textbf{Unmixing} & \textbf{Super-resolution} & \textbf{Cross modal generation} & \textbf{Cloud property retrieval} \\
\hline
MDAS \cite{mdashu2023}& & & & $\checkmark$ & $\checkmark$ & * & * (2.5 m) & & * & * & * & * & \\
HySpecNet 11k \cite{fuchs2023hyspecnet11k}& $\checkmark$ & & & & & & & & & & & & \\
HOD3K \cite{he2023objectHOD3K}& & & & & & & $\checkmark$ & & & & & & \\
Spectral Earth \cite{braham2024spectralearthtraininghyperspectralfoundation}& $\checkmark$ & & & $\checkmark$ & $\checkmark$ & * & & & & & & & \\
Hyper Global 450k \cite{wang2025hypersigma}& $\checkmark$ & & & & & & & & & & & & \\
HYPERVIEW \cite{HYPERVIEW}& & & & & & & & $\checkmark$ & & & & & \\
Toulouse \cite{Toulouse}& $\checkmark$ & & & $\checkmark$ & $\checkmark$ & $\checkmark$ & & & & & & & \\
Green Hyper Spectra \cite{cherif2026greenhyperspectra}& & & & & & & & $\checkmark$ & & & & & \\
Hyper-400K \cite{ji2026specaware}& $\checkmark$ & & & & & & & & & & & & \\
HyperSeg \cite{li2025hyperfreechanneladaptivetuningfreefoundation}& $\checkmark$ & & & * & * & $\checkmark$ & * (0.6--5.0 m) & & & & & & \\
OHID-FF \cite{mani2025OHID-FF}& & & & $\checkmark$ & $\checkmark$ & & $\checkmark$ & & & & & & \\
HyperCap \cite{das2026hypercap}& $\checkmark$ & $\checkmark$ & $\checkmark$ & $\checkmark$ & $\checkmark$ & * & & & & & & & \\
H2Crop \cite{li2026H2Crop}& * & & & $\checkmark$ & $\checkmark$ & * & & & & & & & \\
Chrono Earth-492K \cite{si2026chronoearth492klargescalelong}& $\checkmark$ & & & & & & & & & & & & \\
HyperFM 250K \cite{tushar2026hyperfm}& $\checkmark$ & & & & & & * & & $\checkmark$ & & & & $\checkmark$ \\
HM-Bench \cite{zhang2026hmBench}& & $\checkmark$ & $\checkmark$ & & & & & & & & & & \\
Hyper ImageNet \cite{zeng2026hyperimagenet} & & & & $\checkmark$ & * & $\checkmark$ & * & & & & & & \\
Spectral Earth-MM \cite{braham2026spectralearthfm}& $\checkmark$ & & & $\checkmark$ & $\checkmark$ & * & & & $\checkmark$ & & & $\checkmark$ & \\
\hline
\textbf{Ours} & $\checkmark$ & $\checkmark$ & $\checkmark$ & $\checkmark$ & $\checkmark$ & * & * (1 m) & & $\checkmark$& $\checkmark$ & $\checkmark$ & $\checkmark$ & \\
\hline\hline
\end{tabular}
\label{tab:hsi_eo_tasks}
\end{table*}
To address the bottlenecks discussed in the previous sections, this paper introduces a new large-scale multimodal dataset, \textbf{OFA-HSI}, specifically designed for pre-training hyperspectral foundation models. OFA-HSI is a unified, multimodal dataset for hyperspectral learning in Earth observation. Instead of treating hyperspectral imagery as an isolated data source, it organizes HSI alongside complementary modalities, including multispectral imagery, land-cover products, textual descriptions, and metadata. This design reflects the practical nature of Earth observation, in which different sensors observe the same geographic surface across different spectral ranges, spatial resolutions, and semantic levels.

The dataset connects multiple forms of hyperspectral information, including 30 m satellite HSI and 1 m airborne HSI, with matched modalities such as Sentinel-2 \cite{sentinel2_l2a} multispectral imagery and land-cover maps. The data sources are shown in Table \ref{tab:dataset_sources}. These paired and aligned observations provide a basis for learning spectral-spatial representations that are not restricted to a single sensor or task. Meanwhile, the inclusion of text and metadata introduces a semantic layer, allowing hyperspectral data to be used not only for conventional interpretation tasks but also for vision-language learning and image generation.

OFA-HSI is therefore designed to support both hyperspectral-specific tasks and broader foundation-model training. On the task side, it covers classification, spectral unmixing, multimodal fusion, image enhancement, and hyperspectral generation, as shown in Table \ref{tab:hsi_eo_tasks}. On the model side, it provides a common data structure for learning across modalities and resolutions, making it suitable for developing more general hyperspectral foundation models. In this sense, OFA-HSI shifts hyperspectral dataset construction from task-specific benchmarks toward a unified data infrastructure for scalable Earth observation learning.

\begin{figure*}[t]
	\centering
	\includegraphics[width=1\linewidth]{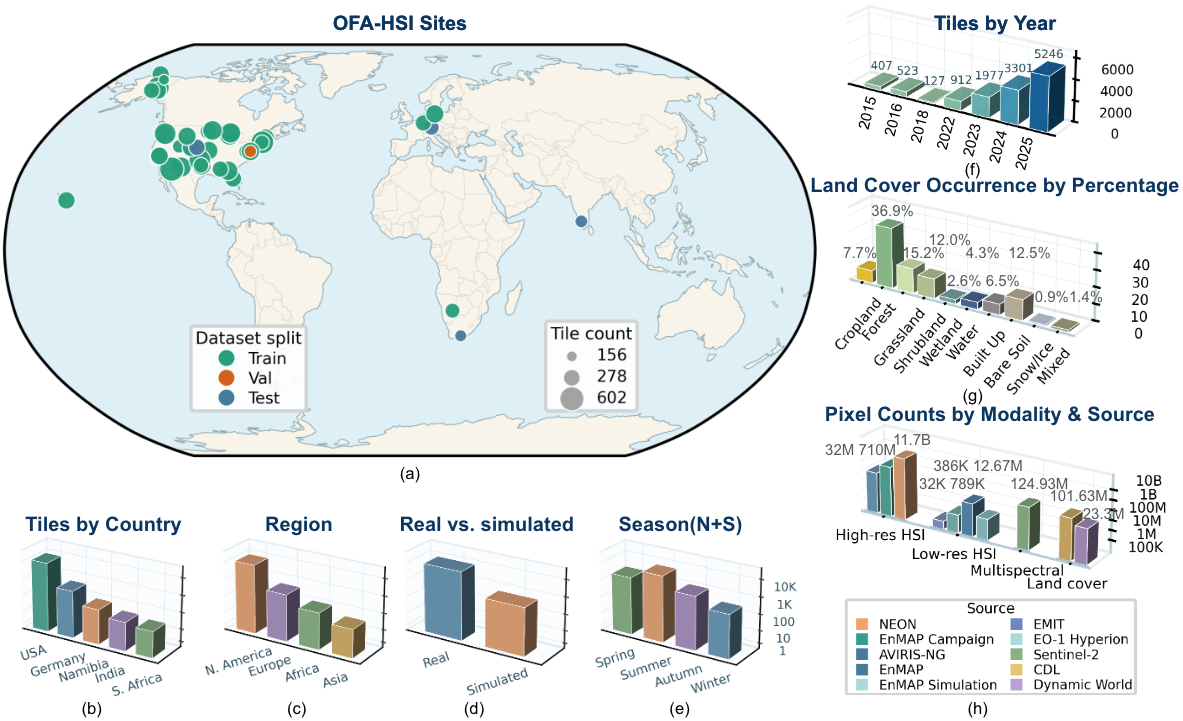}
    \caption{\new{Overview of the spatial coverage and statistical characteristics of the OFA-HSI dataset. (a) Geographic distribution of collection sites, with marker colors indicating training, validation, and test splits and marker sizes representing the number of tiles per site. (b) Distribution of tiles by country. (c) Distribution of tiles by geographic region. (d) Proportions of real and simulated observations. (e) Seasonal distribution across the Northern and Southern Hemispheres. (f) Number of tiles by acquisition year. (g) Percentage distribution of land-cover categories. (h) Nominal pixel counts across different modalities and data sources (logarithmic scale).}}
	\label{fig:stat}
\end{figure*}

\begin{figure*}[t]
	\centering
	\includegraphics[width=1\linewidth]{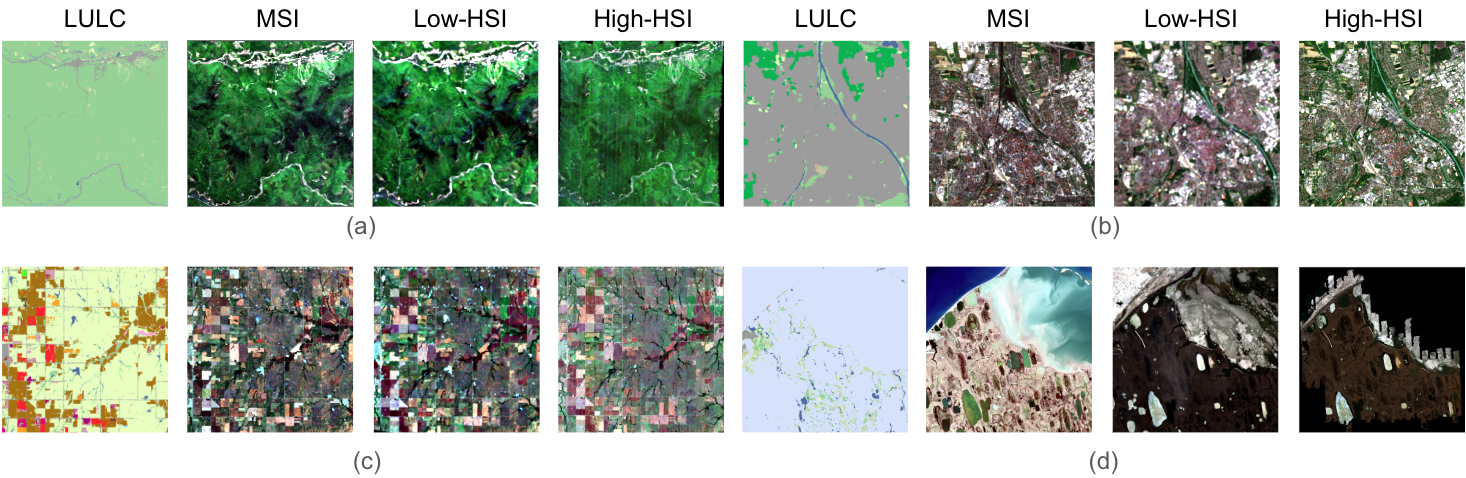}
	\caption{Examples of aligned multimodal data in OFA-HSI. Each example includes the land-cover map (LULC), the multispectral image (MSI), the low-resolution HSI (LR-HSI), and the high-resolution HSI (HR-HSI). (a)--(d) Representative scenes with different land-cover types and spatial structures. Land-cover maps are visualized using the official Google Earth Engine USDA/NASS CDL color palette, with class values and colors following the CDL metadata provided in the Earth Engine Data Catalog.}
	\label{fig:exa}
\end{figure*}

The dataset comprises over 13 billion pixels of geographically and temporally aligned hyperspectral observations. It is primarily derived from real-world and simulated high-resolution data and paired with satellite-scale counterparts. \new{It spans 62 site-year metadata records across the United States, Europe, India, and South Africa, encompassing diverse regions, seasons, and land-cover types.} This design enables consistent cross-scale, cross-modal, and multi-temporal learning, thereby addressing key limitations of existing datasets in supporting large-scale representation learning and multimodal modeling. The geospatial distribution, time span, and data sources are shown in Figure \ref{fig:stat}. Examples of aligned multimodal data are shown in Figure \ref{fig:exa}.
\newcolumntype{L}[1]{>{\raggedright\arraybackslash}p{#1}}

\begin{table*}[t]
\caption{\new{Modalities, Data Sources, and Licensing of the OFA-HSI Dataset}}
\label{tab:dataset_sources}
\centering
\setlength{\tabcolsep}{1.8pt}
\renewcommand{\arraystretch}{1.12}
\begin{tabular}{@{}
L{1.68cm}L{2.28cm}L{1.52cm}L{1.47cm}
L{1.15cm}L{1.15cm}L{0.52cm}L{2.54cm}L{4.05cm}@{}}
\toprule \hline
\textbf{Modality} &
\textbf{Source} &
\textbf{\makecell[l]{Native\\Resolution}} &
\textbf{\makecell[l]{Processed\\Resolution}} &
\textbf{\makecell[l]{Native\\Bands}} &
\textbf{\makecell[l]{Processed\\Bands}} &
\textbf{Records} &
\textbf{License} &
\textbf{Redistribution / Attribution} \\
\midrule

Text prompt &
ChatGPT5.6 Luna \cite{openai_gpt56_luna} &
$\leq$77 tokens/image & -- & N/A & N/A & 62 &
CC BY 4.0 (authors) &
Yes; cite OFA-HSI. \\

Text description &
ChatGPT5.6 Luna &
100--130 words/image & -- & N/A & N/A & 62 &
CC BY 4.0 (authors) &
Yes; cite OFA-HSI. \\

\midrule
\multirow{3}{=}{High-resolution HSI} &
EnMAP Campaign \cite{buddenbaum2020gerolstein,brell2020demmin,beamish2020toolik,milewski2020omongwa,mdashu2023} &
2.4--4\,m & 1\,m & 242 & 216 & 5 &
CC BY 4.0 / CC BY-SA 4.0 &
Yes; attribution; ShareAlike for MDAS. \\

& NEON \cite{neon1,neon2,NEON_Usage_Policy} &
1\,m & 1\,m & 426 & 216 & 55 &
CC BY 4.0 &
Yes; credit NEON. \\

& AVIRIS-NG \cite{NASA_AVIRIS_Open_Data}&
4.5\,m & 1\,m & 425 & 216 & 2 &
NASA open-data policy &
Yes; cite NASA/ORNL DAAC source products. \\

\midrule
\multirow{4}{=}{Low-resolution HSI} &
Hyperion EO-1 \cite{EO1} &
30\,m & 30\,m & 242 & 216 & 2 &
Public Domain &
Yes; USGS citation recommended. \\

& EMIT  \cite{EMIT_L2A_2022}&
60\,m & 30\,m & 285 & 216 & 1 &
NASA Earthdata open-data policy &
Yes; credit NASA/LP DAAC. \\

& EnMAP \cite{EnMAP} &
30\,m & 30\,m & 224 & 216 & 54 &
EnMAP Data License v1.1 &
DLR authorization required for downloadable pixel data. \\

& EnMAP Campaign &
30\,m & 30\,m & 242 & 216 & 5 &
CC BY 4.0 / CC BY-SA 4.0 &
Yes; attribution; ShareAlike for MDAS. \\

\midrule
MSI &
Sentinel-2 \cite{sentinel2_l2a,Copernicus_Sentinel_License} &
10/20\,m & 10\,m & 10 & 10 & 62 &
Copernicus Sentinel Data Legal Notice &
Yes; credit Copernicus; indicate modifications. \\

\midrule
\multirow{2}{=}{Land-cover} &
CDL \cite{USDA_NASS_CDL_2024} &
10/30\,m & 10\,m & 1 & 1 & 48 &
Public Domain &
Yes; USDA NASS citation recommended. \\

& Google Dynamic World \cite{Google_DynamicWorld_V1} &
10\,m & 10\,m & 1 & 1 & 14 &
CC BY 4.0 &
Yes; credit Google/WRI/National Geographic. \\
\hline
\bottomrule 
\end{tabular}

\parbox{\textwidth}{\scriptsize \vspace{2pt}
\textit{Note:} Processed resolutions indicate resampled grids rather than improved native spatial resolution. Licenses refer to the original data sources. EnMAP satellite data require DLR account authorization for unrestricted redistribution of downloadable pixel-level products. We therefore will upload the EnMAP data to the EOC Portal for download. EnMAP Campaign licenses vary by site, but all can be public.
}
\end{table*}

\newcommand{\cmark}{\checkmark}
\newcommand{\na}{--}
\newcolumntype{L}[1]{>{\raggedright\arraybackslash}p{#1}}

\begin{table*}[t]
\caption{\new{Summary of Preprocessing Operations Applied to Each Data Source}}
\label{tab:preprocessing_summary}
\centering
\setlength{\tabcolsep}{2.0pt}
\renewcommand{\arraystretch}{1.15}
\begin{tabular}{@{}L{2cm}L{4cm}L{3cm}cccccccc@{}}
\toprule \hline
\multirow{2}{*}{\textbf{Step}} &
\multirow{2}{*}{\textbf{Operation}} &
\multirow{2}{*}{\textbf{Purpose}} &
\multicolumn{2}{c}{\textbf{HR HSI}} &
\multicolumn{3}{c}{\textbf{LR HSI}} &
\textbf{MSI} &
\multicolumn{2}{c}{\textbf{LULC}} \\
\cmidrule(lr){4-5}
\cmidrule(lr){6-8}
\cmidrule(lr){9-9}
\cmidrule(l){10-11}
&
&
&
\makecell[c]{NEON\\L2} &
\makecell[c]{EnMAP\\Campaign L2} &
\makecell[c]{EO-1\\L1} &
\makecell[c]{EnMAP\\L2} &
\makecell[c]{EnMAP\\Campaign L2} &
\makecell[c]{Sentinel-2\\L1C/L2A} &
\makecell[c]{CDL\\L3} &
\makecell[c]{DW\\L3} \\
\midrule

Atmospheric correction
& L1-to-L2A conversion or use of provided L2/L2A products
& Improve physical consistency
&   &   & \cmark &   &   & \cmark  &   &   \\

Bad-band removal
& Remove water-absorption and invalid spectral bands
& Improve spectral quality
& \cmark & \cmark & \cmark & \cmark & \cmark &   &   &   \\

Cloud or quality masking
& Remove cloudy, invalid, or contaminated observations
& Reduce contaminated samples
&   &  & \cmark & \cmark &   & \cmark &   &   \\

Geometric alignment
& Match images to site-level spatial grids
& Ensure spatial consistency
& \cmark & \cmark & \cmark & \cmark & \cmark & \cmark & \cmark & \cmark \\

Spectral resampling
& Align HSI wavelengths to EnMAP-like bands
& Enable cross-sensor HSI training
& \cmark & \cmark & \cmark &   & \cmark &   &   &   \\

Radiometric normalization
& Convert scaled digital values to reflectance
& Stabilize model training
& \cmark & \cmark & \cmark & \cmark & \cmark & \cmark &   &   \\

Label harmonization
& Preserve CDL codes or remap DW labels to CDL-like codes
& Unify land-cover labels
&   &   &   &   &   &   & \cmark & \cmark \\

Patch extraction
& Sliding-window sampling over aligned products
& Construct training samples
& \cmark & \cmark & \cmark & \cmark & \cmark & \cmark & \cmark & \cmark \\

Metadata generation
& Record wavelength, sensor, location, and date
& Support foundation-model conditioning
& \cmark & \cmark & \cmark & \cmark & \cmark & \cmark & \cmark & \cmark \\

Split construction
& Site-year record-level partitioning with heterogeneous test-domain selection
& Separate acquisition records across subsets
& \cmark & \cmark & \cmark & \cmark & \cmark & \cmark & \cmark & \cmark \\
\hline
\bottomrule
\end{tabular}
\end{table*}

\subsection{OFA-HSI Construction}

OFA-HSI is organized into five aligned modalities covering different spatial, spectral, and semantic levels. These modalities include low-resolution HSI, high-resolution HSI, multispectral imagery, land-cover maps, and text annotations. The construction process focuses on spectral harmonization, spatial alignment, and cross-modal correspondence across sites and acquisition years. Table~\ref{tab:preprocessing_summary} summarizes the main preprocessing steps.

\subsubsection{M1: Low-resolution HSI}

M1 provides large-scale spaceborne hyperspectral observations and serves as the low-resolution reference of OFA-HSI. The data mainly come from EO-1 Hyperion, EnMAP, \new{EMIT,} and simulated EnMAP Campaign products~\cite{buddenbaum2020gerolstein,brell2020demmin,beamish2020toolik,milewski2020omongwa}. Hyperion provides historical observations before the end of the EO-1 mission, while EnMAP extends the dataset with recent acquisitions.

EO-1 Hyperion L1T data were converted to surface reflectance using the 6S radiative transfer model through Py6S~\cite{wilson2013py6s}. Uncalibrated bands and bands strongly affected by atmospheric absorption were removed. The remaining spectra were resampled to the EnMAP spectral configuration using the EnMAP center wavelengths and full width at half maximum (FWHMs).

For EnMAP, we directly use the official L2A surface reflectance products. The same water-absorption regions and invalid observations were removed. After spectral harmonization, both Hyperion and EnMAP data follow a common 216-band spectral representation. This common spectral space reduces differences between sensors and supports joint training across data sources.

\subsubsection{M2: High-resolution HSI}

M2 provides fine spatial details that are not available in spaceborne HSI and forms cross-resolution HSI observations with M1. The main sources are NEON airborne HSI~\cite{neon1,neon2} and EnMAP Campaign data. NEON covers multiple sites in the United States, while the EnMAP Campaign data provide additional airborne observations from different regions. We also include MDAS~\cite{mdashu2023}, an EnMAP-like simulated dataset generated using the EeteS framework~\cite{eetes}. \new{Some AVIRIS-NG data were included to broaden the sensor sources.}

All high-resolution HSI products were mapped to the same 216-band spectral configuration as M1. Invalid observations were removed before spectral resampling. NEON tiles were mosaicked at the site level and aligned with the corresponding low-resolution HSI. For experiments using 10\,m HSI, the target grid was derived directly from the 30\,m HSI grid so that each low-resolution pixel corresponds to a $3\times3$ block.

The EnMAP Campaign products were normalized to a common 1\,m spatial resolution when used as high-resolution HSIs. Their spectral bands were also mapped to the common EnMAP-like configuration. M2 therefore provides high-resolution spectral and spatial information for super-resolution, fusion, unmixing, and other cross-resolution tasks.

\subsubsection{M3: Middle-resolution MSI}

M3 provides multispectral observations at an intermediate spatial scale between M1 and M2. Sentinel-2 reflectance imagery is used as the main MSI source. \new{We obtain the data from the Google Earth Engine \cite{gorelick2017googlegee} \texttt{COPERNICUS/S2\_SR\_HARMONIZED} collection for data later than 2017, and \texttt{COPERNICUS/S2\_HARMONIZED} for data before 2017. For the earlier observations, Level-1C top-of-atmosphere reflectance was converted to surface reflectance through an additional atmospheric correction procedure.} We retain ten bands: B2, B3, B4, B5, B6, B7, B8, B8A, B11, and B12.

For each site, Sentinel-2 observations were selected around the corresponding HSI acquisition period. Candidate images were screened based on valid coverage, cloud contamination, and temporal distance. A single cloud-free observation was used when available. Otherwise, observations within an expanded temporal window (up to 90 days) were combined to fill cloudy or invalid regions.

The final Sentinel-2 products were generated at 10\,m resolution and aligned with the HSI modalities. M3 connects the spatial scales of airborne and spaceborne HSI and supports HSI--MSI fusion, MSI-to-HSI reconstruction, and other cross-modal tasks.

\subsubsection{M4: Land-Cover Maps with Fine-Grained Categories}

M4 provides pixel-level semantic information for OFA-HSI. For sites in the United States, land-cover labels are mainly obtained from the USDA Cropland Data Layer (CDL)~\cite{USDA_NASS_CDL_2024}. CDL provides detailed crop categories together with other common land-cover classes. The original CDL class codes are retained without class merging. \new{CDL is an annually produced land-cover classification product, with one map representing each calendar year. We retrieve the corresponding annual CDL map from the USDA/NASS/CDL collection in Google Earth Engine, using the calendar year of the target HSI pairing month when that product is available. Unlike image-specific classifications, CDL does not provide an exact acquisition date for each pixel. Its annual labels therefore serve as year-level land-cover references rather than temporally coincident observations.}

For regions outside CDL coverage, Google Dynamic World~\cite{Google_DynamicWorld_V1} is the primary alternative source. \new{Dynamic World provides 10\,m land-cover predictions derived from Sentinel-2 imagery, with classifications generated for individual Sentinel-2 acquisitions. It therefore offers more frequent temporal observations than the annual CDL product. We retrieve Dynamic World observations for the target pairing month using the same progressive temporal search window settings as Sentinel-2, expanding the search by 0, 15, 30, 45, 60, and 90 days as needed. The pixel-wise modal class across the selected observations is used to construct the final land-cover map.} Its classes are mapped to a common CDL-like coding system, including water, trees, grass, flooded vegetation, crops, shrub/scrub, built area, bare ground, and snow/ice. \new{Specifically, the nine Dynamic World class indices are converted to CDL-like codes as follows: water (0$\rightarrow$111), trees (1$\rightarrow$63), grass (2$\rightarrow$176), flooded vegetation (3$\rightarrow$195), crops (4$\rightarrow$44), shrub/scrub (5$\rightarrow$152), built area (6$\rightarrow$82), bare ground (7$\rightarrow$131), and snow/ice (8$\rightarrow$112). Missing or unmapped labels are assigned a value of 0. This fixed mapping provides a common numerical representation while preserving the original CDL codes for CDL-derived annotations. It does not imply exact semantic equivalence between the two classification products.}

The land-cover maps are spatially aligned with the corresponding remote-sensing imagery. \new{Both CDL-derived and Dynamic World-derived maps are exported at 10\,m spacing using the site-specific projected coordinate system and spatial extent. The source of each map and its associated temporal information are retained to distinguish annual CDL labels from Dynamic World observations.} We provide 10\,m labels where available for alignment with M2 and M3. These labels support classification and segmentation \new{and provide semantic context for conditional generation.}

\subsubsection{M5: Textual Descriptions and Metadata}
\begin{figure*}[t]
	\centering
	\includegraphics[width=0.9\linewidth]{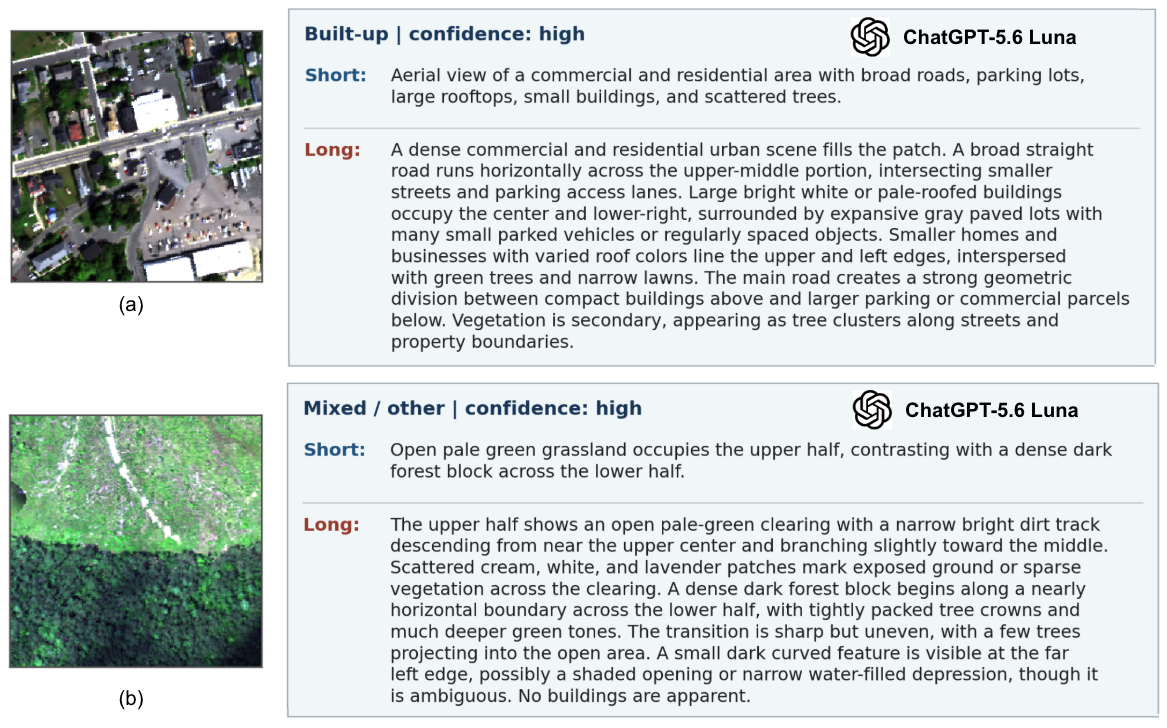}

	\caption{Examples of VLM-generated text annotations in OFA-HSI. Each sample includes the image patch, the primary land-cover label, the confidence level, the short prompt, and the long description. (a) Built-up scene. (b) Mixed land-cover scene.}
	\label{fig:gpt}
\end{figure*}

M5 connects remote-sensing imagery with natural language and provides supervision for hyperspectral vision-language and generative modeling. HSI-aligned visual scene descriptions were generated for both $512\times512$ and $256\times256$ patches. Using the NEON 1 km tiles as the spatial reference, each tile was divided into a $2\times2$ grid for the 512-pixel patches and a $4\times4$ grid for the 256-pixel patches. A small overlap was retained near patch boundaries, while the patches remained largely non-redundant. Each annotation is linked to its source image, site, spatial location, and associated metadata. \new{
The RGB-derived text annotations were generated using ChatGPT5.6 Luna (OpenAI API model identifier: \texttt{gpt-5.6-luna})~\cite{openai_gpt56_luna}. The annotations describe visually observable scene semantics rather than hyperspectral-specific absorption features.
} Examples are shown in Figure \ref{fig:gpt}.

\begin{figure*}[t]
	\centering
	\includegraphics[width=0.9\linewidth]{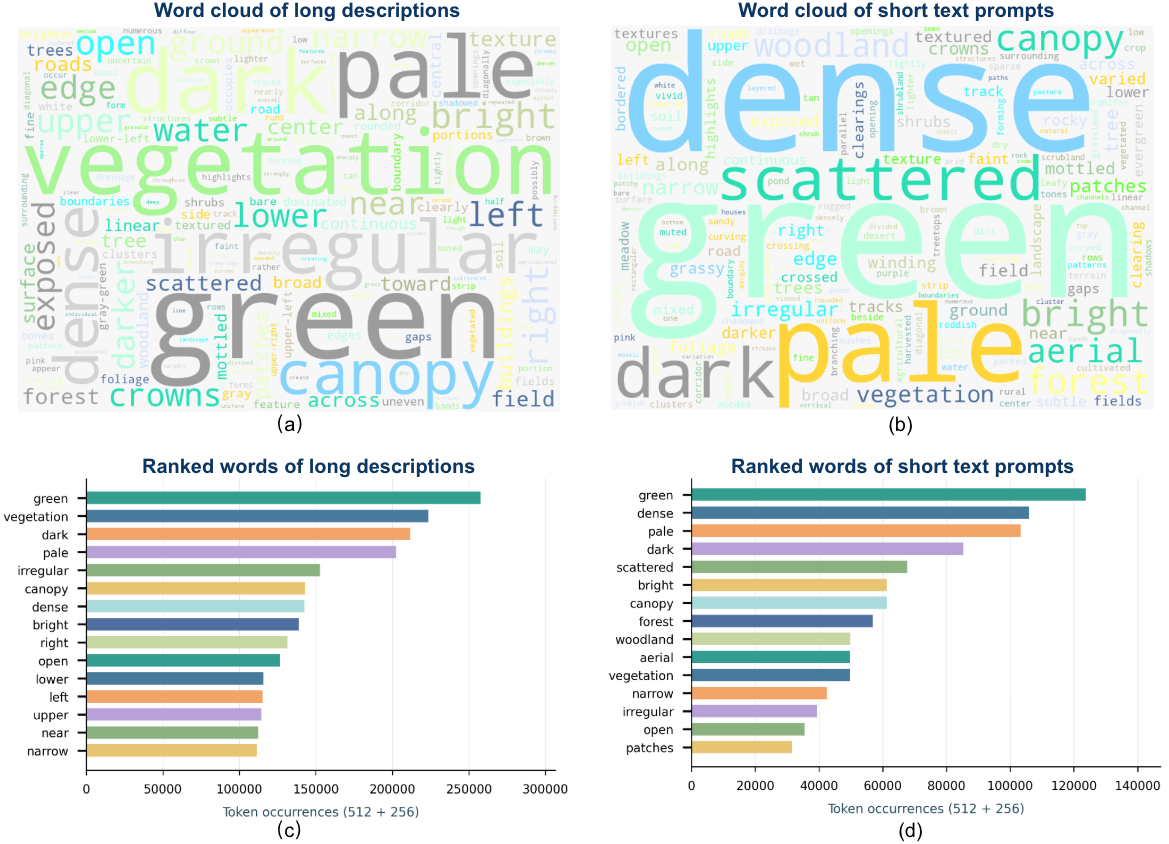}

	\caption{\new{Word-frequency distributions and ranked words of the OFA-HSI text annotations. (a,c) Long descriptions. (b,d) Short prompts. Larger words indicate higher occurrence frequencies in the corresponding corpus.}}
	\label{fig:cloud}
\end{figure*}

Each patch contains two types of text annotation. The short prompt provides a compact description of the main visual content and is intended for image-text matching and conditional generation. The long description provides more detailed information about land-cover composition, spatial layout, visible objects, texture, and uncertainty. The word cloud, which represents the word frequency distribution of long and short text captions, is shown in Figure \ref{fig:cloud}. Together, the two annotation types provide language supervision at different levels of detail.

The annotation process also generates visual pseudo-labels for primary and secondary land-cover types, along with confidence scores and a brief rationale. These labels follow a fixed taxonomy covering cropland, forest, grassland, shrubland, wetland, water, built-up areas, bare soil or rock, snow or ice, and mixed or other regions. They are treated as VLM-generated pseudo-labels.

Black background and invalid regions were excluded from the visual interpretation to reduce incorrect descriptions near image boundaries. All generated outputs were checked against a predefined schema before being included in the dataset. M5 provides large-scale HSI-aligned language resources for vision--language modeling, captioning, and conditional hyperspectral generation.

\subsection{Quality Control}
\subsubsection{Dataset Quality Summary}

\begin{table}[t]
\centering
\setlength{\tabcolsep}{4.1pt}
\renewcommand{\arraystretch}{1.15}
\caption{\new{Summary of temporal matching, invalid-data rates, and benchmark splits in OFA-HSI.}}
\begin{tabular}{p{1.5cm}p{1.5cm}p{2.8cm}cc}
\hline\hline
\textbf{Category} & \textbf{Group} & \textbf{Criterion} & \textbf{Pairs} & \textbf{Ratio} \\
\hline
\multirow{4}{*}{\shortstack{Temporal\\matching}}
& Simulated & LR-HSI derived from HR-HSI & 5 & 8.1\% \\
& Strict & $\Delta t \leq 30$ days & 36 & 58.1\% \\
& Relaxed & $30 < \Delta t \leq 90$ days & 16 & 25.8\% \\
& Long-gap & $90 < \Delta t \leq 148$ days & 5 & 8.1\% \\
\hline
\multirow{3}{*}{\shortstack{Invalid-data\\rate}}
& Low & $r_{\mathrm{inv}} \leq 5\%$ & 43 & 69.4\% \\
& Moderate & $5\% < r_{\mathrm{inv}} \leq 20\%$ & 11 & 17.7\% \\
& High & $20\% < r_{\mathrm{inv}} \leq 60\%$ & 8 & 12.9\% \\
\hline
\multirow{3}{*}{\shortstack{Benchmark\\split}}
& Training & -- & 57 & 91.9\% \\
& Validation & -- & 1 & 1.6\% \\
& Test & -- & 4 & 6.5\% \\
\hline\hline
\end{tabular}
\label{tab:dataset_quality_summary}
\end{table}

Table~\ref{tab:dataset_quality_summary} summarizes the temporal matching, invalid-data rates, and benchmark splits of OFA-HSI. The full table, including site names and metadata, is available in our GitHub repository. To preserve geographic and environmental diversity, we retain multimodal pairs with sufficient valid spatial overlap, including pairs with relatively large acquisition gaps. Real-world pairs are divided into strict ($\Delta t\leq30$ days), relaxed ($30<\Delta t\leq90$ days), and long-gap ($90<\Delta t\leq148$ days) groups. For simulated pairs, LR-HSI is generated directly from the corresponding HR-HSI.

\new{Acquisition times} are included in the metadata, allowing users to select subsets according to their temporal requirements. The invalid-data rate, $r_{\mathrm{inv}}$, is computed over the common spatial coverage of the aligned modalities. Samples are grouped into low ($r_{\mathrm{inv}}\leq5\%$), moderate ($5\%<r_{\mathrm{inv}}\leq20\%$), and high ($20\%<r_{\mathrm{inv}}\leq60\%$) invalid-data categories. 

\new{We split the dataset into training, validation, and test sets by data record. The four test sites, 2018\_MDAS, 2024\_STER, 2023\_BioSCape, and 2016\_Mudumalai, are intentionally selected to constitute heterogeneous evaluation domains.} They differ in continent, acquisition year, sensor/source, scene composition, and data-generation characteristics. Each site contains hyperspectral and aligned multimodal observations. \new{The dataset is partitioned at the site-year acquisition-record level rather than enforcing geographical disjointness across all subsets. In particular, SERC-2022 is included in training, whereas SERC-2025 is reserved for validation. Their geographical footprints overlap, so the validation results reflect evaluation on a temporally distinct acquisition record rather than generalization to an unseen geographical location.}
\subsubsection{Cross-modal Quality Assessment}

\begin{table*}[t]
\centering
\fontsize{8}{9.6}\selectfont
\setlength{\tabcolsep}{2pt}
\renewcommand{\arraystretch}{1.1}
\caption{\new{Cross-modal spectral consistency. Values are reported as median [Q1, Q3].}}

\begin{tabular}{lccccccc}
\hline\hline
\textbf{Group} &
\shortstack{\textbf{HR--LR HSI}\\\textbf{SAM ($^\circ$)$\downarrow$}} &
\shortstack{\textbf{HR HSI--MSI}\\\textbf{SAM ($^\circ$)$\downarrow$}} &
\shortstack{\textbf{HR HSI--MSI}\\\textbf{RMSE$\downarrow$}} &
\shortstack{\textbf{HR HSI--MSI}\\\textbf{$r$$\uparrow$}} &
\shortstack{\textbf{LR HSI--MSI}\\\textbf{SAM ($^\circ$)$\downarrow$}} &
\shortstack{\textbf{LR HSI--MSI}\\\textbf{RMSE$\downarrow$}} &
\shortstack{\textbf{LR HSI--MSI}\\\textbf{$r$$\uparrow$}} \\
\hline
Strict
& 5.44 [3.82, 8.89] & 2.67 [1.88, 4.77]
& 0.021 [0.013, 0.036] & 0.997 [0.988, 0.999]
& 2.95 [1.89, 6.44] & 0.025 [0.013, 0.043]
& 0.997 [0.985, 0.999] \\
Relaxed
& 7.73 [5.32, 13.22] & 3.09 [1.99, 4.87]
& 0.021 [0.014, 0.032] & 0.996 [0.989, 0.998]
& 5.95 [3.18, 11.28] & 0.039 [0.024, 0.058]
& 0.987 [0.947, 0.996] \\
Long-gap
& 11.77 [7.71, 21.92] & 3.19 [1.73, 7.08]
& 0.029 [0.017, 0.063] & 0.996 [0.974, 0.999]
& 5.91 [3.57, 13.29] & 0.057 [0.035, 0.088]
& 0.989 [0.929, 0.996] \\
Simulated
& 1.88 [0.72, 6.47] & 7.57 [4.01, 13.23]
& 0.051 [0.032, 0.073] & 0.954 [0.842, 0.990]
& 5.47 [2.54, 12.28] & 0.039 [0.021, 0.063]
& 0.979 [0.870, 0.996] \\
\hline
Overall
& 6.22 [4.09, 10.96] & 2.95 [1.94, 5.47]
& 0.023 [0.014, 0.039] & 0.996 [0.986, 0.999]
& 3.75 [2.28, 9.49] & 0.032 [0.016, 0.055]
& 0.994 [0.968, 0.998] \\

\hline\hline
\end{tabular}%

\label{tab:spectral_consistency}
\end{table*}

\begin{table}[t]
\centering
\fontsize{8}{9.6}\selectfont
\setlength{\tabcolsep}{5.5pt}
\renewcommand{\arraystretch}{1.1}
\caption{\new{Cross-modal geometric consistency. Values represent estimated relative displacement in meters.}}
\begin{tabular}{lcccc}
\hline\hline
\textbf{Modality Pair} &
\shortstack{\textbf{Mean $\pm$ SD}\\\textbf{(m)$\downarrow$}} &
\shortstack{\textbf{Median}\\\textbf{(m)$\downarrow$}} &
\shortstack{\textbf{Q1--Q3}\\\textbf{(m)}} &
\shortstack{\textbf{P95}\\\textbf{(m)$\downarrow$}} \\
\hline
MSI--HR HSI
& 10.48 $\pm$ 12.15 & 5.80 & 2.81--11.69 & 34.67 \\
MSI--LR HSI
& 60.95 $\pm$ 56.19 & 32.11 & 13.77--97.47 & 168.49 \\
LR HSI--HR HSI
& 50.78 $\pm$ 49.64 & 23.00 & 9.54--97.75 & 134.55 \\
\hline\hline
\end{tabular}%
\label{tab:geometric_consistency}
\end{table}

We assessed cross-modal consistency using valid locations sampled separately from each site. Only locations that were valid across all compared modalities were retained. Cloud-contaminated, no-data, and background pixels were excluded using the masks generated during preprocessing. We randomly sample 100 valid geospatial positions from each site and evaluate the consistency.

For the HSI-to-HSI comparison, HR-HSI was aggregated to the LR-HSI grid. Each 30\,m LR-HSI pixel corresponds to a $30\times30$ block in the standardized 1\,m HR-HSI. The HR-HSI spectra within each block were averaged and compared with the LR-HSI spectrum at the same location. Spectral consistency was evaluated using Spectral Angle Mapper (SAM) \cite{yuhas1992sam}.

For the HSI-to-MSI comparison, the harmonized HSI spectra were converted to Sentinel-2-like bands using the corresponding spectral response functions. HR-HSI was compared with Sentinel-2 MSI at 10\,m resolution. For the LR-HSI comparison, Sentinel-2 MSI was aggregated to the 30\,m grid. We report SAM, root mean squared error (RMSE), and Pearson's correlation coefficient (CC). Pearson's $r$ was computed between paired spectral vectors.

\new{As shown in Table~\ref{tab:spectral_consistency}, the overall HR-HSI--MSI comparison yields a median SAM of $2.95^\circ$, an RMSE of 0.023, and a correlation coefficient of 0.996. The corresponding LR-HSI--MSI values are $3.75^\circ$, 0.032, and 0.994. The median HR--LR HSI SAM is $6.22^\circ$. These results indicate generally good spectral agreement among the aligned modalities, although differences remain between the HSI resolutions and the independently acquired MSI observations.}

\new{Among the real-world pairs, the strict subset shows the best overall consistency, with an HR--LR HSI SAM of $5.44^\circ$ and an LR-HSI--MSI SAM of $2.95^\circ$. As the acquisition gap increases, the HR--LR HSI SAM rises from $5.44^\circ$ in the strict subset to $7.73^\circ$ in the relaxed subset and $11.77^\circ$ in the long-gap subset. The LR-HSI--MSI RMSE also increases from 0.025 to 0.039 and 0.057, respectively. Other metrics show less consistent changes across the groups. The simulated subset has the lowest HR--LR HSI SAM ($1.88^\circ$), as both HSI products originate from the same observation. However, it shows the largest HR-HSI--MSI SAM ($7.57^\circ$) and RMSE (0.051), reflecting greater differences from the independently acquired MSI data. Acquisition dates are retained in the metadata so that users can select image pairs according to their temporal requirements.}

These datasets are geographically matched. All hyperspectral observations are aligned using spectral response functions and resampled to a unified spectral configuration consisting of 216 spectral bands. The spatial resolution of airborne HSI is standardized at 1\,m, while satellite HSI remains at 30\,m resolution. Temporal alignment is also performed to ensure that most of the paired images are acquired within 3 months of each other. All satellite data provided in the dataset are radiometrically calibrated and atmospherically corrected surface reflectance products. Authoritative land-cover datasets are used as reference annotations to improve label reliability. These procedures ensure the dataset provides consistent, trustworthy training data for machine learning applications.

\new{We further assess the geometric consistency of the aligned modalities by estimating their relative spatial displacement. This evaluation focuses on spatial correspondence between images. We consider three modality pairs: MSI--HR HSI, MSI--LR HSI, and LR HSI--HR HSI. Table~\ref{tab:geometric_consistency} reports the mean and standard deviation, median, interquartile range, and 95th percentile of the estimated displacement in meters. MSI--HR HSI shows the smallest displacement, with a median of 5.80\,m and a mean of 10.48\,m. The median displacement increases to 23.00\,m for LR HSI--HR HSI and 32.11\,m for MSI--LR HSI. These results indicate closer geometric agreement between MSI and HR HSI. Pairs involving LR HSI exhibit larger estimated spatial offsets and greater variability. This is likely because the lower spatial resolution makes it more difficult to identify reliable features for geometric matching. The reported values describe estimated relative displacement rather than absolute geolocation accuracy.}

\begin{table*}[t]
\caption{\new{Statistics of the text annotations.}}
\label{tab:text_annotation_statistics}
\centering
\setlength{\tabcolsep}{2.5pt}
\renewcommand{\arraystretch}{1.15}{%
\begin{tabular}{lccccccc}
\hline\hline
\textbf{Text} & \textbf{Patch size} & \textbf{Number} & \textbf{Mean chars} & \textbf{Mean tokens} &
\textbf{\shortstack{Mean type--token ratio}} &
\textbf{Corpus distinct} &
\textbf{\shortstack{CLIPScore 100}} \\
\hline
Short prompt & 512 & 35722 & 238.0039 & 36.3822 & 0.9380 & 0.0123 & $29.5222 \pm 2.3624$ \\
& 256 & 136438 & 128.5174 & 19.7230 & 0.9728 & 0.0137 & $27.9140 \pm 2.1801$ \\
Long description & 512 & 35722 & 755.0256 & 116.8558 & 0.7850 & 0.0069 & $29.5523 \pm 2.3556$ \\
& 256 & 136438 & 736.1291 & 110.5475 & 0.7756 & 0.0066 & $29.0437 \pm 2.1406$ \\
\hline\hline
\end{tabular}%
}
\end{table*}

\subsubsection{Human Quality Assessment}
\label{sec:human_quality_assessment}

\new{To complement the automated quality-control procedures, we conducted a manual check of the generated captions and land-cover annotations. Two independent evaluators assessed the samples using a common ordinal scale from 0 to 5, with higher scores indicating better quality. All ratings were collected independently, and missing or non-applicable ratings were excluded from the corresponding statistics.}

\new{We adopted a site-year-stratified sampling strategy, with additional consideration of land-cover diversity. For each site-year, 20 image patches of size $512\times512$ were sampled, without subsequent supplementary sampling. Each selected parent patch was associated with four spatially corresponding $256\times256$ subpatches. Both a short prompt and a long description were evaluated for each image, yielding two caption evaluations at $512\times512$ and eight at $256\times256$ per complete parent-patch group. Each caption was evaluated along four dimensions: (i) factual accuracy, measuring consistency with visually observable image content; (ii) hallucination avoidance, assessing whether the caption contained unsupported claims; (iii) land-cover correctness, evaluating the described land-cover categories; and (iv) spatial correctness, assessing spatial relationships and arrangements. Scores of 0, 1, 2, 3, 4, and 5 respectively indicated completely incorrect or unsupported content, predominantly incorrect content, substantial inconsistencies, partial agreement with noticeable errors, mostly correct content with minor errors, and accurate content with no evident inconsistencies. Criteria that could not be meaningfully assessed were marked as not applicable (N/A) rather than assigned a numerical score.}

\new{Both CDL and Dynamic World (DW) are established land-cover products, although their classifications are subject to errors. According to the USDA, the producer's accuracy of major crop categories in CDL is generally between 85\% and 95\%, while the reported overall crop classification accuracy for the 2024 product is 77.5\%~\cite{USDA_NASS_CDL_2024}. Dynamic World achieves 73.8\% overall agreement with expert consensus labels in its original validation study~\cite{Google_DynamicWorld_V1}. These reported accuracies reflect the products' respective validation protocols and do not directly represent their accuracy at OFA-HSI sites. Moreover, CDL is an annual classification product derived from satellite observations collected throughout the growing season. Although the CDL year is matched to the HSI acquisition year, the observation dates may differ. Dynamic World provides more frequent Sentinel-2-based classifications, but differences in acquisition time and classification errors can still affect the resulting labels. We therefore conducted an independent visual assessment of the land-cover annotations. The audit covered 62 site-year cases, including 48 annotated using CDL and 14 using DW. Two independent evaluators assessed the consistency of the annotations with the corresponding optical imagery across nine land-cover categories: cropland, forest, shrubland, grassland, water, wetland, developed land, barren land, and snow/ice. Each category was rated only when it could be meaningfully evaluated in the scene. An additional diversity criterion assessed whether the represented land-cover composition was consistent with the visually observable landscape. The same 0--5 scale was used: 0 indicated severe inconsistency, 1 very limited agreement, 2 substantial disagreement, 3 broadly correct patterns with noticeable discrepancies, 4 good agreement with minor discrepancies, and 5 close agreement in class presence and spatial distribution. Absent or visually indeterminate categories were excluded. These ratings assess visual semantic consistency rather than independently verified pixel-level classification accuracy.}

\new{Table~\ref{tab:human_quality_audit} reports the pooled median and interquartile range $[Q_1,Q_3]$ of valid ratings from both evaluators. We additionally report the number of paired valid ratings, $N$, and the mean absolute inter-rater difference, $\mathrm{MAE}=\frac{1}{N}\sum_{i=1}^{N}|s_i^{(1)}-s_i^{(2)}|$, where $s_i^{(1)}$ and $s_i^{(2)}$ denote the scores assigned to the same item by the two evaluators. Lower MAE indicates closer agreement between evaluators. Missing ratings were excluded from the corresponding calculations.}

\begin{table}[t]
\centering
\setlength{\tabcolsep}{1pt}
\renewcommand{\arraystretch}{1.12}
\caption{\new{Human audit of captioning quality and land-cover
consistency. Scores range from 0 to 5 (higher is better).
Values are pooled median [Q1, Q3]. $N$ denotes paired
ratings, and MAE measures inter-rater disagreement.
Missing ratings are excluded. Captioning results include
all evaluated sites.}}
\begin{tabular}{lcccccc}
\hline\hline
\multicolumn{7}{c}{\textbf{Captioning Quality}} \\
\hline
& \multicolumn{3}{c}{\textbf{Short Prompts}} &
  \multicolumn{3}{c}{\textbf{Long Description}} \\
\cline{2-4}\cline{5-7}
\textbf{Criterion} &
\textbf{Median [Q1, Q3]} & \textbf{$N$} & \textbf{MAE$\downarrow$} &
\textbf{Median [Q1, Q3]} & \textbf{$N$} & \textbf{MAE$\downarrow$} \\
\hline
\multicolumn{7}{l}{\textit{$256\times256$}} \\
Factual        & 5 [4, 5] & 4815 & 0.69 & 5 [4, 5] & 4816 & 0.63 \\
Hallucination  & 5 [4, 5] & 4815 & 0.66 & 5 [4, 5] & 4816 & 0.74 \\
Land-cover     & 5 [5, 5] & 4717 & 0.55 & 5 [5, 5] & 4752 & 0.52 \\
Spatial        & 5 [5, 5] & 3155 & 0.23 & 5 [5, 5] & 4753 & 0.41 \\
\hline
\multicolumn{7}{l}{\textit{$512\times512$}} \\
Factual        & 5 [4, 5] & 1204 & 0.65 & 5 [4, 5] & 1204 & 0.65 \\
Hallucination  & 5 [4, 5] & 1204 & 0.72 & 4 [4, 5] & 1204 & 0.76 \\
Land-cover     & 5 [5, 5] & 1183 & 0.52 & 5 [4, 5] & 1192 & 0.58 \\
Spatial        & 5 [5, 5] & 979  & 0.20 & 5 [5, 5] & 1185 & 0.41 \\
\hline\hline
\multicolumn{7}{c}{\textbf{Land-Cover Consistency}} \\
\hline
& \multicolumn{3}{c}{\textbf{CDL}} &
  \multicolumn{3}{c}{\textbf{Dynamic World}} \\
\cline{2-4}\cline{5-7}
\textbf{Category} &
\textbf{Median [Q1, Q3]} & \textbf{$N$} & \textbf{MAE$\downarrow$} &
\textbf{Median [Q1, Q3]} & \textbf{$N$} & \textbf{MAE$\downarrow$} \\
\hline
Cropland  & 4 [3, 5]    & 18  & 1.50 & 3 [2.25, 3.75] & 1  & 2.00 \\
Forest    & 4 [3, 5]    & 36  & 1.25 & 3 [3, 4]       & 11 & 0.91 \\
Shrubland & 4 [3, 4]    & 29  & 1.17 & 3 [3, 4]       & 12 & 1.08 \\
Grassland & 4 [3, 4.25] & 40  & 1.38 & 3 [3, 3.75]    & 13 & 1.08 \\
Water     & 4 [4, 5]    & 39  & 1.46 & 3 [2, 4]       & 12 & 1.33 \\
Wetland   & 4 [3, 4]    & 23  & 1.04 & 2.5 [2, 3]     & 2  & 0.00 \\
Developed & 4 [3, 5]    & 41  & 1.22 & 3 [2, 4]       & 9  & 1.11 \\
Barren    & 3 [3, 4]    & 29  & 0.59 & 3 [3, 3]       & 12 & 0.50 \\
Snow/Ice  & 3 [1.5, 3]  & 1   & 4.00 & 2 [1, 4]       & 3  & 2.67 \\
\hline
Overall   & 4 [3, 5]    & 256 & 1.22 & 3 [3, 4]       & 75 & 1.05 \\
\hline
Diversity & 3 [3, 4.75] & 45  & 1.29 & 3 [2, 3]       & 14 & 0.57 \\
\hline\hline
\end{tabular}
\label{tab:human_quality_audit}
\end{table}

\subsubsection{Scale and Quality of the Text Annotations}

The text annotations were generated at two spatial scales. The dataset contains 35,722 patches at 512 pixels and 136,438 patches at 256 pixels. Each patch is paired with one short prompt and one long description. Table~\ref{tab:text_annotation_statistics} summarizes the annotation statistics. The short prompts describe the main image content, while the long descriptions provide more information about land-cover types and spatial layout.

\new{Short prompts exhibit higher type--token ratios and corpus-level distinct scores~\cite{li2016diversity} than long descriptions at both spatial scales, indicating greater lexical diversity relative to their length. In contrast, long descriptions show more lexical repetition, largely associated with their greater length and recurring land-cover and spatial terminology. These trends are consistent across the 512- and 256-pixel patches, highlighting differences in the linguistic characteristics of the two annotation types. These values indicate greater lexical repetition in the long descriptions, while the short prompts contain a higher proportion of distinct vocabulary. Image--text consistency was assessed using CLIPScore~\cite{hessel2021clipscore}, computed between each generated annotation and its corresponding RGB representation. The CLIPScore results indicate that both short prompts and long descriptions maintain comparable alignment with the RGB image content at the 512-pixel scale. At the 256-pixel scale, long descriptions achieve better alignment than short prompts, suggesting that more detailed semantic descriptions can be beneficial for smaller image patches. Overall, the results support the semantic consistency of the generated text annotations with the corresponding RGB imagery, although CLIPScore alone does not establish factual accuracy.}

\new{Overall, the annotations provide two levels of textual detail at both spatial scales. They support remote-sensing vision--language tasks such as image--text retrieval, vision--language model pretraining, caption generation, and multimodal representation learning. Since the annotations were generated by a vision--language model rather than written and exhaustively verified by human annotators, they should be treated as pseudo-captions. Possible errors include incorrect object descriptions, confusion between similar land-cover types, repeated sentence structures, and descriptions of invalid or black-background regions.}

\section{Research Opportunities Enabled by OFA-HSI}

The proposed OFA-HSI dataset is designed to provide a unified data infrastructure that supports multiple hyperspectral learning tasks. As illustrated in Figure~\ref{fig:ofa_hsi}, the dataset integrates five complementary data modalities, enabling a wide spectrum of research opportunities in hyperspectral remote sensing. The experiments below evaluate OFA-HSI at three levels: representation learning, cross-modal reconstruction, and semantic generation.
\subsection{Pretraining and Foundation-model Adaptation}
To evaluate the value of OFA-HSI for pretraining and foundation-model adaptation, we conduct experiments across several learning paradigms. These include self-supervised learning using HSI data (M2), text-to-image (T2I) and mask-to-image (M2I) generation using HSI and multimodal conditions (M2+M5), and hyperspectral vision-language modeling using paired HSI and text annotations (M2+M5). These experiments examine whether OFA-HSI can improve pretrained representations and support adaptation to different downstream tasks.
\subsubsection{Self-supervised Learning (M2)}

\new{We evaluate the effect of OFA-HSI on hyperspectral self-supervised pretraining by continuing HyperSIGMA training experiments. Both the spatial and spectral branches are initialized from the official HyperSIGMA Base Spatial MAE and Spectral MAE checkpoints at epoch 1599. We then construct two continued-pretraining branches with the same training budget. The OFA-HSI branch is trained for 300k steps using the 1 m high-resolution HSI subset of OFA-HSI. The experiments are conducted on four NVIDIA RTX 3090 GPUs. The comparison branch is trained for the same 300k steps using all AVIRIS-NG data in Hyper400K. The same optimization settings are used for both branches. All held-out validation and test data records are excluded from OFA-HSI pretraining.}

\new{Both branches use the harmonized 216-band HSI representation. We integrate our 216 bands via a spectral encoder into the official HyperSIGMA model. The released checkpoints have 100 spectral tokens. We continue training the HyperSIGMA model, increasing the number of spectral tokens from 100 to 216. For the spatial MAE, the released 100-band patch-embedding and reconstruction weights are interpolated along the spectral dimension to initialize the 216-band model. For the spectral MAE, each input band is treated as one spectral token. The 216-band model therefore uses 216 spectral tokens. The spectral positional embeddings and reconstruction weights from the original checkpoint are interpolated to the new spectral dimension. The full 216-band HSI is retained during pretraining and downstream evaluation.}

\new{The OFA-HSI and Hyper400K checkpoints are evaluated together with the official HyperSIGMA checkpoints. Masked HSI reconstruction is evaluated on the held-out SERC validation data. All models use the same 216-band input and a 75\% masking ratio. The reconstruction metrics are calculated on the masked area. We report the mean and standard deviation over 200 evaluation patches.}

\new{Table~\ref{tab:rehypersigma_reconstruction} shows that both continued-pretraining branches clearly outperform the official checkpoints in masked reconstruction. For spatial reconstruction, OFA-HSI gives the best results on all six metrics. It reduces the mean squared error (MSE) from 0.0208 to 0.0053 and increases SSIM from 0.3948 to 0.7148. Hyper400K yields similar results but is slightly worse than OFA-HSI across all spatial metrics. For spectral reconstruction, the two continued-pretraining branches are also close to each other. OFA-HSI yields lower RMSE and MAE, and higher peak signal-to-noise ratio (PSNR) and structural similarity index measure (SSIM), while Hyper400K yields a slightly lower SAM. These results show that both pretraining corpora improve HyperSIGMA's spatial and spectral reconstruction capabilities under the same 300k-step budget.}

\new{We further evaluate the three initializations using few-shot HSI classification. For each class, 20 spatially contiguous labeled pixels are used for training, and all remaining labeled pixels are used for testing. The same splits are used for all three models, with seeds 42 and 123. On 2018\_MDAS and 2024\_STER, Hyper400K achieves the highest OA, Kappa, mean intersection over union (mIoU), Macro-F1, and Weighted-F1. OFA-HSI gives the highest average accuracy (AA) on 2024\_STER. On the external BioSCape or EMIT scene, OFA-HSI performs best on OA, Kappa, mIoU, Macro-F1, and Weighted-F1, while Hyper400K gives the highest AA. The differences in Mudumalai are less stable due to the small and highly imbalanced class distribution. Overall, the results show that the two 300k-step pretraining corpora lead to different transfer behavior. Hyper400K is stronger on MDAS and STER, whereas OFA-HSI shows better transfer on several metrics for the external BioSCape or EMIT scene.}

\begin{table*}[t]
\centering
\setlength{\tabcolsep}{2pt}
\renewcommand{\arraystretch}{1.03}
\caption{\new{Reconstruction and downstream classification performance of the official HyperSIGMA checkpoints and the checkpoints after continued training on OFA-HSI and Hyper400K. Masked HSI reconstruction results are reported as mean $\pm$ standard deviation across 200 evaluation patches, whereas classification results are reported as mean $\pm$ standard deviation across independent training runs with seeds 42 and 123.}}
\begin{tabular}{p{1.7cm}p{1.4cm}cccccc}
\hline\hline
\multicolumn{8}{c}{\textbf{Masked HSI Reconstruction}} \\
\hline
\textbf{Branch} & \textbf{Model} & \textbf{MSE$\downarrow$} & \textbf{RMSE$\downarrow$} & \textbf{MAE$\downarrow$} & \textbf{PSNR (dB)$\uparrow$} & \textbf{SSIM$\uparrow$} & \textbf{SAM ($^\circ$)$\downarrow$} \\
\hline
\multirow{3}{1.6cm}{\raggedright Spatial Reconstruction}
& Official & $0.0208 \pm 0.0105$ & $0.1343 \pm 0.0529$ & $0.1142 \pm 0.0473$ & $19.3666 \pm 7.7270$ & $0.3948 \pm 0.1861$ & $40.1567 \pm 6.7170$ \\
& OFA-HSI & $\mathbf{0.0053 \pm 0.0038}$ & $\mathbf{0.0661 \pm 0.0310}$ & $\mathbf{0.0415 \pm 0.0202}$ & $\mathbf{26.8295 \pm 11.1747}$ & $\mathbf{0.7148 \pm 0.1297}$ & $\mathbf{5.2498 \pm 3.0298}$ \\
& Hyper400K & $0.0056 \pm 0.0039$ & $0.0676 \pm 0.0315$ & $0.0422 \pm 0.0203$ & $26.5732 \pm 10.9801$ & $0.7125 \pm 0.1296$ & $6.3313 \pm 2.7714$ \\

\multirow{3}{1.6cm}{\raggedright Spectral Reconstruction}
& Official & $0.0071 \pm 0.0045$ & $0.0768 \pm 0.0343$ & $0.0510 \pm 0.0249$ & $25.3603 \pm 10.8178$ & $0.6842 \pm 0.1373$ & $10.9684 \pm 6.7691$ \\
& OFA-HSI & $\mathbf{0.0040 \pm 0.0025}$ & $\mathbf{0.0575 \pm 0.0258}$ & $\mathbf{0.0354 \pm 0.0170}$ & $\mathbf{27.6979 \pm 10.2851}$ & $\mathbf{0.7828 \pm 0.0973}$ & $10.3178 \pm 5.2529$ \\
& Hyper400K & $0.0040 \pm 0.0026$ & $0.0580 \pm 0.0261$ & $0.0358 \pm 0.0172$ & $27.6270 \pm 10.3111$ & $0.7761 \pm 0.1007$ & $\mathbf{10.2964 \pm 5.1471}$ \\
\hline
\multicolumn{8}{c}{\textbf{Few-Shot HSI Classification}} \\
\hline
\textbf{Dataset} & \textbf{Model} & \textbf{OA$\uparrow$} & \textbf{AA$\uparrow$} & \textbf{Kappa$\uparrow$} & \textbf{mIoU$\uparrow$} & \textbf{Macro-F1$\uparrow$} & \textbf{Weighted-F1$\uparrow$} \\
\hline
\multirow{3}{1.6cm}{\raggedright 2018\_MDAS}
& Official & $0.4893 \pm 0.0244$ & $0.5533 \pm 0.0410$ & $0.2823 \pm 0.0017$ & $0.2210 \pm 0.0170$ & $0.3199 \pm 0.0130$ & $0.5611 \pm 0.0084$ \\
& OFA-HSI & $0.4834 \pm 0.1220$ & $0.5674 \pm 0.0703$ & $0.2950 \pm 0.0806$ & $0.2336 \pm 0.0430$ & $0.3244 \pm 0.0289$ & $0.5533 \pm 0.0868$ \\
& Hyper400K & $\mathbf{0.5661 \pm 0.0046}$ & $\mathbf{0.5873 \pm 0.0508}$ & $\mathbf{0.3759 \pm 0.0205}$ & $\mathbf{0.2406 \pm 0.0139}$ & $\mathbf{0.3352 \pm 0.0234}$ & $\mathbf{0.6355 \pm 0.0254}$ \\

\multirow{3}{1.6cm}{\raggedright 2024\_\new{STER}}
& Official & $0.4146 \pm 0.0117$ & $0.4157 \pm 0.0209$ & $0.3258 \pm 0.0221$ & $0.1360 \pm 0.0121$ & $0.2054 \pm 0.0167$ & $0.4861 \pm 0.0172$ \\
& OFA-HSI & $0.5209 \pm 0.0312$ & $\mathbf{0.4905 \pm 0.0350}$ & $0.4354 \pm 0.0378$ & $0.1727 \pm 0.0131$ & $0.2441 \pm 0.0120$ & $0.5866 \pm 0.0241$ \\
& Hyper400K & $\mathbf{0.5492 \pm 0.0393}$ & $0.4851 \pm 0.0472$ & $\mathbf{0.4640 \pm 0.0490}$ & $\mathbf{0.1828 \pm 0.0287}$ & $\mathbf{0.2566 \pm 0.0297}$ & $\mathbf{0.6169 \pm 0.0277}$ \\

\multirow{3}{1.6cm}{\raggedright 2023\_ BioSCape}
& Official & $0.2479 \pm 0.1099$ & $0.5060 \pm 0.0485$ & $0.0986 \pm 0.0040$ & $0.1054 \pm 0.0129$ & $0.1766 \pm 0.0114$ & $0.3005 \pm 0.0871$ \\
& OFA-HSI & $\mathbf{0.3098 \pm 0.0277}$ & $0.5113 \pm 0.0170$ & $\mathbf{0.1142 \pm 0.0784}$ & $\mathbf{0.1191 \pm 0.0234}$ & $\mathbf{0.1926 \pm 0.0354}$ & $\mathbf{0.3574 \pm 0.0589}$ \\
& Hyper400K & $0.3006 \pm 0.0787$ & $\mathbf{0.5143 \pm 0.0487}$ & $0.1057 \pm 0.1070$ & $0.1171 \pm 0.0323$ & $0.1889 \pm 0.0430$ & $0.3343 \pm 0.0815$ \\

\multirow{3}{1.6cm}{\raggedright 2016\_ Mudumalai}
& Official & $0.3466 \pm 0.3358$ & $0.5279 \pm 0.0724$ & $0.0005 \pm 0.0080$ & $0.1048 \pm 0.0695$ & $0.1583 \pm 0.0813$ & $0.4459 \pm 0.3643$ \\
& OFA-HSI & $0.3676 \pm 0.3806$ & $0.5400 \pm 0.0830$ & $0.0037 \pm 0.0029$ & $0.1093 \pm 0.0827$ & $0.1614 \pm 0.0979$ & $0.4556 \pm 0.4031$ \\
& Hyper400K & $\mathbf{0.4217 \pm 0.4285}$ & $\mathbf{0.5443 \pm 0.0897}$ & $\mathbf{0.0052 \pm 0.0003}$ & $\mathbf{0.1231 \pm 0.0937}$ & $\mathbf{0.1763 \pm 0.1045}$ & $\mathbf{0.5014 \pm 0.4220}$ \\
\hline\hline
\end{tabular}
\label{tab:rehypersigma_reconstruction}
\end{table*}
\begin{figure*}[t]
	\centering
	\includegraphics[width=0.9\linewidth]{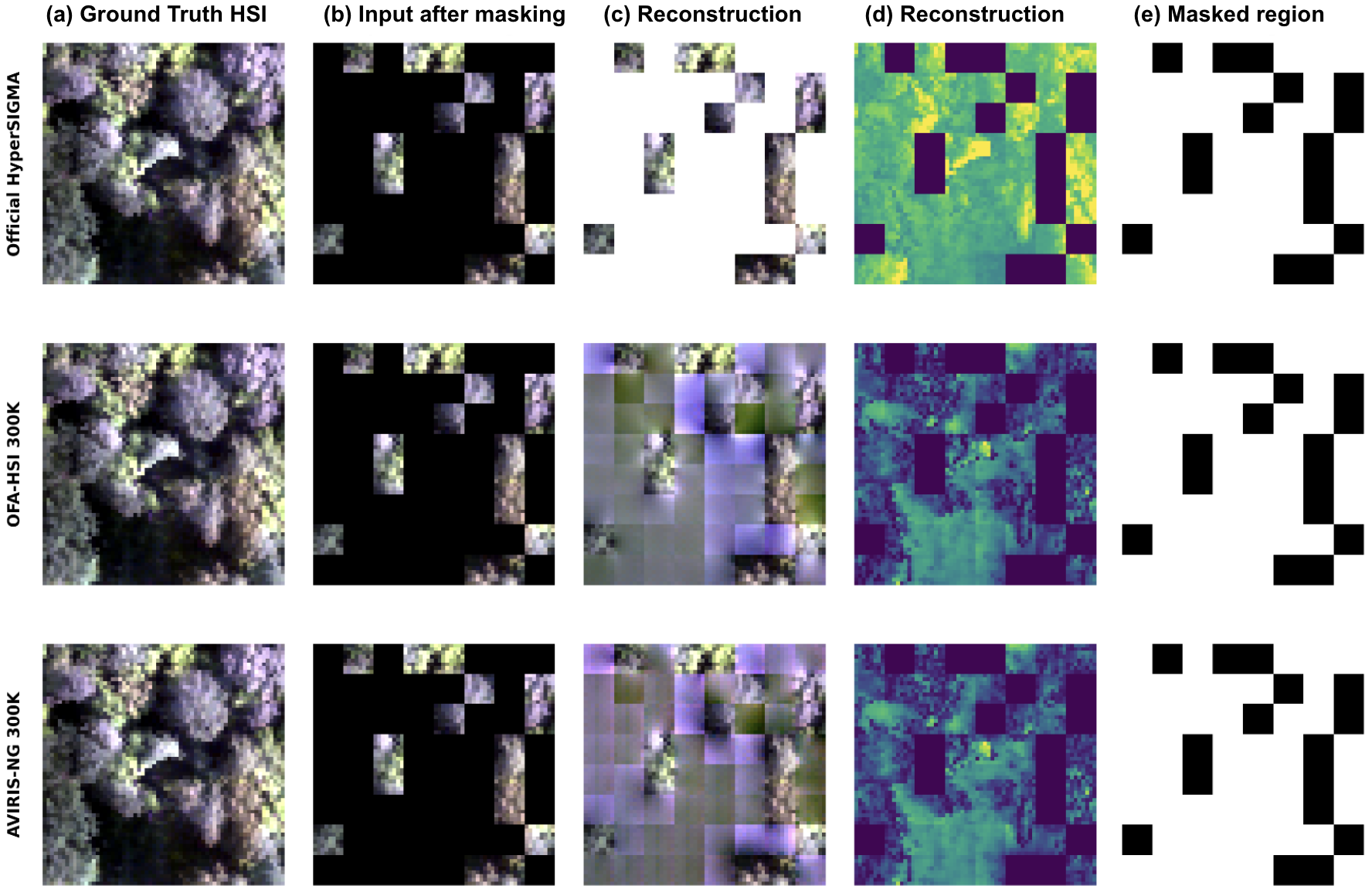}

	\caption{\new{Qualitative comparison of masked HSI reconstruction using the official HyperSIGMA checkpoint and model variants trained on OFA-HSI continues training and Hyper400K continues training on the validation set SERC. From top to bottom, the rows correspond to Official HyperSIGMA, OFA-HSI continues training, and Hyper400K continues training, respectively. From left to right, the columns show (a) ground-truth HSI, (b) masked input, (c) reconstructed image, (d) reconstruction error map, and (e) spatial mask. All models are evaluated using the same input and masking pattern, with black regions in the spatial mask indicating masked patches.}}
	\label{fig:ssl}
\end{figure*}
\subsubsection{Text-to-Image and Mask-to-Image Generation (M2+M5)}

The paired HSI and text annotations in OFA-HSI provide semantic and spatial supervision for generating hyperspectral images. We evaluate this capability using HSIGene as the base model. Starting from the pretrained checkpoint, we perform continued training for 20,000 steps using $256\times256$ HR-HSI samples from all training sites. The original and adapted checkpoints are evaluated under text-conditioned and mask-conditioned generation settings.

\new{The original 216-band hyperspectral imagery was adapted to the 48-channel HSIGene input space. We define 48 uniformly spaced target wavelengths from 400 to 1000 nm. For each target wavelength, we select the nearest available source band according to the source wavelength metadata.}

For text-to-image generation, the input text describes the main land-cover and the spatial structure of the target scene. For mask-to-image generation, spatial conditions are extracted from the corresponding RGB representations following the HSIGene procedure, while the paired text provides semantic guidance. The spatial conditions include segmentation maps and other structural representations supported by the original framework.

For each test sample, the two checkpoints use the same random seed and inference settings to reduce sampling variation. Hyperspectral images are generated using 50 denoising diffusion implicit model (DDIM) sampling steps~\cite{song2021ddim}. Performance is evaluated using RMSE, mean relative absolute error (MRAE), SAM, MSSIM~\cite{wang2004ssim}, MPSNR, and spectral information divergence (SID)~\cite{chang1999sid}. The mean and standard deviation over all test samples are reported in Table~\ref{tab:hsi_generation_captioning_results}.

Continued training on OFA-HSI improves all six metrics for both generation settings and both test scenes. In text-to-image generation on 2018\_MDAS, RMSE decreases from 0.2411 to 0.1532, MRAE decreases from 4.0307 to 1.9907, and MPSNR increases from 13.40 to 18.25\,dB. On 2024\_STER, RMSE decreases from 0.1913 to 0.1242, SAM decreases from 14.4042 to 10.3820, and MPSNR increases by 4.55\,dB.

Similar improvements are observed for mask-to-image generation. RMSE decreases from 0.2280 to 0.1320 on 2018\_MDAS and from 0.1732 to 0.1062 on 2024\_STER. MSSIM increases from 0.3389 to 0.4572 and from 0.4999 to 0.6509, respectively. The adapted model also reduces SID from 0.0745 to 0.0358 on 2024\_STER, indicating improved spectral-distribution consistency.

\begin{figure*}[t!]
	\centering
	\includegraphics[width=0.9\linewidth]{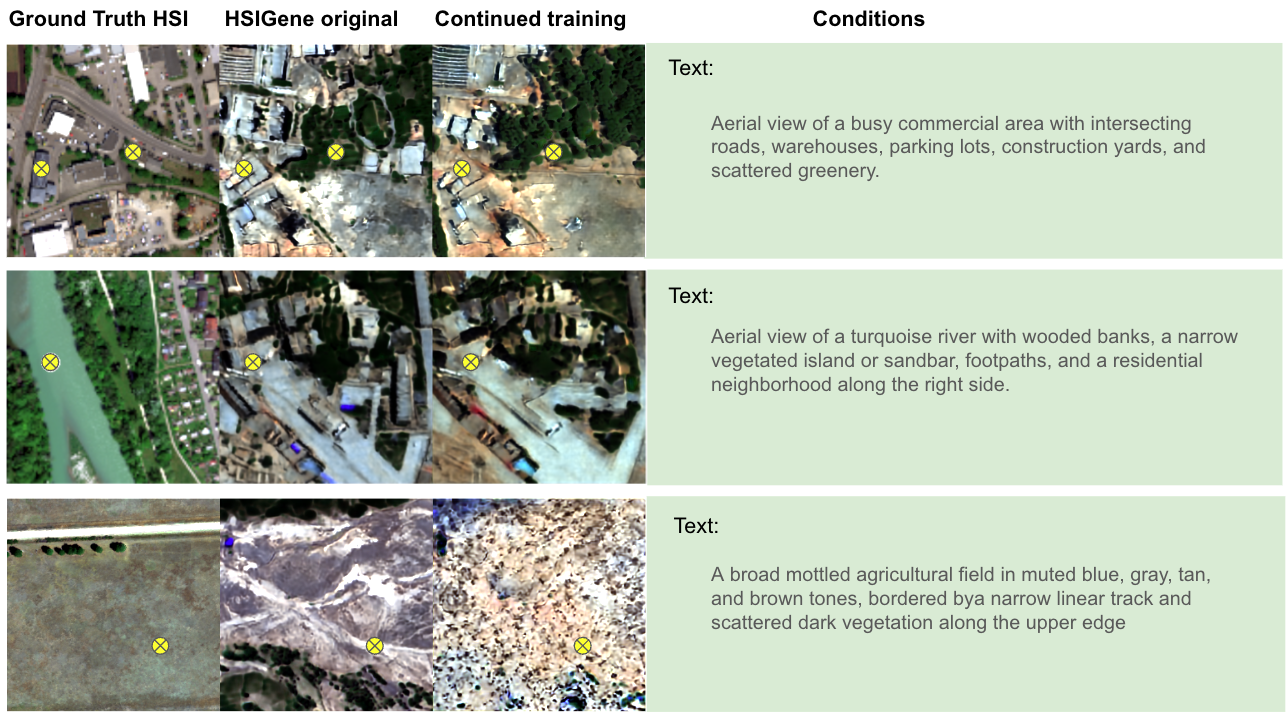}\\
    \small(a)\\ \vspace{-5pt}
    \includegraphics[width=0.9\linewidth]{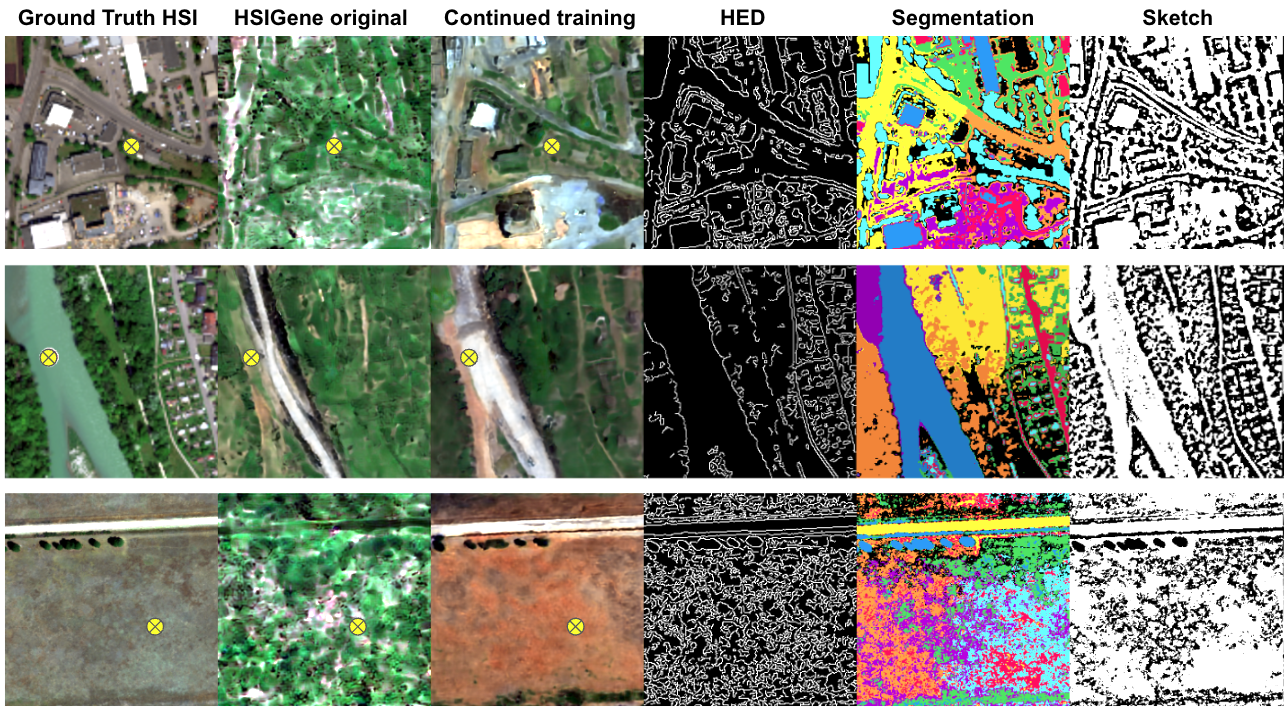}\\ 
    \small(b)\\ \vspace{-5pt}
    \caption{\new{Qualitative comparison of hyperspectral image generation using the original HSIGene model and the model after continued training on OFA-HSI: (a) Text-conditioned generation results for two representative scenes, with the corresponding text prompts. (b) Image-conditioned generation results for the same scenes using HED edges, segmentation maps, and sketches as spatial conditions.}}

	\label{fig:hsigene}
\end{figure*}

\begin{figure*}[t!]
	\centering
    \includegraphics[width=1\linewidth]{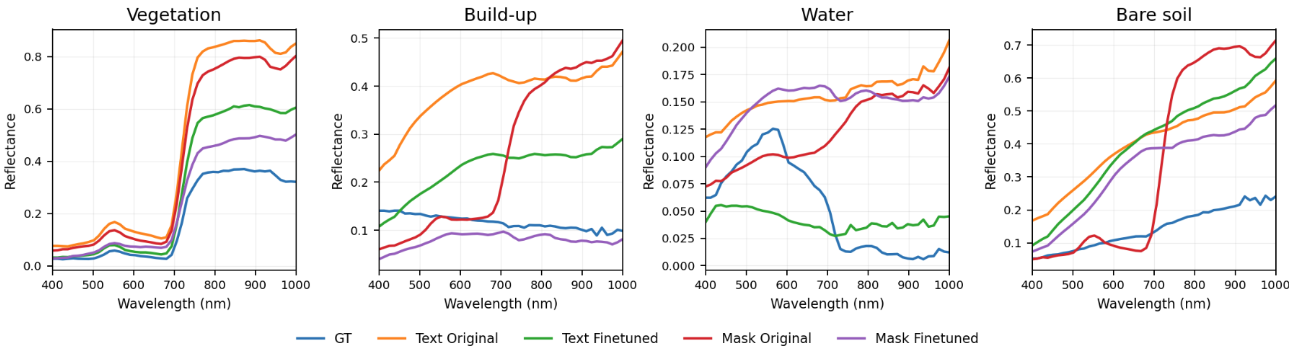}\\
    \caption{\new{Qualitative comparison of hyperspectral image generation using the original HSIGene model and the model after continued training on OFA-HSI: Spectral reflectance profiles of representative vegetation, built-up, water, and bare-soil pixels. Yellow markers in Figure 7 indicate the sampled pixel locations.}}

	\label{fig:hsigene2}
\end{figure*}

The qualitative examples in Figure~\ref{fig:hsigene} and Figure \ref{fig:hsigene2} support the quantitative results. Compared with the original checkpoint, the adapted model produces scenes that better preserve road layouts, building distributions, field boundaries, and other spatial structures specified by the conditions. The generated images also preserve clear spatial textures and fine structural details. These results demonstrate that OFA-HSI can effectively support the adaptation of pretrained hyperspectral generative models for both semantic and spatially controlled generation.

\new{The reference-based metrics above mainly measure paired conditional fidelity and do not fully characterize generative quality. We therefore additionally evaluate spectral-distribution similarity, sample diversity, and condition fidelity. For spectral-distribution similarity, we compute the 1-Wasserstein distance (W1) between the real and generated reflectance distributions at each wavelength and average it across all 48 bands \cite{peyre2019computational}. We also use the sliced Wasserstein distance (SWD) to compare the real and generated 48-dimensional spectral distributions through random one-dimensional projections \cite{deshpande2018generative}. Both metrics are computed for each test patch and reported as the mean $\pm$ standard deviation over 40 patches. Diversity is evaluated using eight fixed conditions and five random seeds for each model. We calculate the mean pairwise spectral angle mapper (SAM) distance among generated HSI samples under the same condition, then average it across the eight conditions \cite{kruse1993spectral}. This metric is used to assess within-condition spectral variability and is not interpreted as a measure for which larger values are necessarily better. Text-condition fidelity is assessed by converting the generated HSI to RGB using a fixed wavelength mapping and computing the cosine similarity between CLIP image and text embeddings \cite{radford2021learning}. This provides a proxy for visual--textual alignment rather than a direct measure of hyperspectral fidelity. For M2I, structural fidelity is assessed using the mean boundary F1 score between the generated-image boundaries and the HED, segmentation-boundary, sketch, and MLSD conditions \cite{martin2004learning,pang2024hsigenefoundationmodelhyperspectral}.}

\new{Continued training on OFA-HSI consistently improves spectral-distribution agreement for both T2I and M2I generation, as reflected by substantial reductions in SWD and mean-band W1. For T2I, the improved spectral fidelity is accompanied by higher text-condition consistency, while sample diversity is preserved. For M2I, spectral-distribution similarity also improves markedly, whereas text and structural fidelity remain broadly stable. The changes in diversity SAM indicate differences in output variability without clear evidence of diversity collapse. Overall, these results suggest that continued training enhances the spectral realism of generated HSI while maintaining conditional consistency and sample diversity.}

\begin{table*}[t]
\centering
\setlength{\tabcolsep}{1pt}
\renewcommand{\arraystretch}{1.15}
\caption{\new{Quantitative evaluation results on HSI generation and captioning. Results are reported as the mean $\pm$ standard deviation across different image patches.}}
\begin{tabular}{p{1.5cm}p{1.4cm}cccccc}
\hline\hline
\multicolumn{8}{c}{\textbf{Text-conditioned HSI Generation (T2I)}}\\
\hline
\textbf{Dataset} & \textbf{Model} & \textbf{RMSE$\downarrow$} & \textbf{MRAE$\downarrow$} & \textbf{SAM ($^\circ$)$\downarrow$} & \textbf{MSSIM$\uparrow$} & \textbf{MPSNR$\uparrow$} & \textbf{SID$\downarrow$}\\
\hline
2018\_MDAS & HSIGene & $0.2411\pm0.0548$ & $4.0307\pm2.5833$ & $21.6521\pm7.7693$ & $0.2161\pm0.0819$ & $13.4032\pm2.1554$ & $0.1858\pm0.1192$\\
& Continued training & $\mathbf{0.1532\pm0.0402}$ & $\mathbf{1.9907\pm1.4315}$ & $\mathbf{17.9049\pm5.7697}$ & $\mathbf{0.3280\pm0.1054}$ & $\mathbf{18.2534\pm2.8353}$ & $\mathbf{0.1512\pm0.0957}$\\
2024\_STER & HSIGene & $0.1913\pm0.0552$ & $1.0794\pm0.5584$ & $14.4042\pm5.2426$ & $0.3734\pm0.0965$ & $15.6138\pm2.6595$ & $0.0629\pm0.0481$\\
& Continued training & $\mathbf{0.1242\pm0.0503}$ & $\mathbf{0.6065\pm0.3658}$ & $\mathbf{10.3820\pm4.7670}$ & $\mathbf{0.4909\pm0.1227}$ & $\mathbf{20.1622\pm3.1801}$ & $\mathbf{0.0471\pm0.0557}$\\
\hline
\multicolumn{8}{c}{\textbf{Image Conditions-guided HSI Generation (M2I)}}\\
\hline
\textbf{Dataset} & \textbf{Model} & \textbf{RMSE$\downarrow$} & \textbf{MRAE$\downarrow$} & \textbf{SAM ($^\circ$)$\downarrow$} & \textbf{MSSIM$\uparrow$} & \textbf{MPSNR$\uparrow$} & \textbf{SID$\downarrow$}\\
\hline
2018\_MDAS & HSIGene & $0.2280\pm0.0447$ & $2.4751\pm1.8559$ & $16.5929\pm6.2223$ & $0.3389\pm0.0834$ & $16.9543\pm1.8482$ & $0.1271\pm0.0807$\\
& Continued training & $\mathbf{0.1320\pm0.0281}$ & $\mathbf{1.3284\pm1.1792}$ & $\mathbf{15.4355\pm5.2769}$ & $\mathbf{0.4572\pm0.0945}$ & $\mathbf{20.3599\pm2.6150}$ & $\mathbf{0.1188\pm0.0763}$\\
2024\_STER & HSIGene & $0.1732\pm0.0453$ & $0.6751\pm0.3431$ & $14.0661\pm4.6925$ & $0.4999\pm0.0742$ & $19.6405\pm2.3158$ & $0.0745\pm0.0428$\\
& Continued training & $\mathbf{0.1062\pm0.0505}$ & $\mathbf{0.4853\pm0.3148}$ & $\mathbf{9.2590\pm3.7586}$ & $\mathbf{0.6509\pm0.0889}$ & $\mathbf{22.1307\pm3.5460}$ & $\mathbf{0.0358\pm0.0340}$\\
\hline
\multicolumn{8}{c}{\textbf{Complementary Generative Evaluation}}\\
\hline
\textbf{Task} & \textbf{Model} & \multicolumn{6}{c}{\begin{tabular*}{0.67\textwidth}{@{\extracolsep{\fill}}ccccc@{}}\textbf{SWD$\downarrow$}  & \textbf{Mean-band W1$\downarrow$} & \textbf{Diversity (SAM)} & \textbf{Text fidelity$\uparrow$} & \textbf{Structural fidelity$\uparrow$}\end{tabular*}}\\
\hline
T2I & HSIGene & \multicolumn{6}{l}{\begin{tabular*}{0.62\textwidth}{@{\extracolsep{\fill}}ccccc@{}}$0.1480\pm0.0584$ & $0.1668\pm0.0671$ & $0.2563\pm0.0022$ & $0.2357\pm0.0378$ & --\end{tabular*}}\\
& Continued training & \multicolumn{6}{l}{\begin{tabular*}{0.62\textwidth}{@{\extracolsep{\fill}}ccccc@{}}$\mathbf{0.0747\pm0.0434}$ & $\mathbf{0.0827\pm0.0525}$ & $0.2792\pm0.0230$ & $\mathbf{0.2534\pm0.0298}$ & --\end{tabular*}}\\
M2I & HSIGene & \multicolumn{6}{l}{\begin{tabular*}{0.72\textwidth}{@{\extracolsep{\fill}}ccccc@{}}$0.1337\pm0.0527$ & $0.1303\pm0.0461$ & $0.1200\pm0.0923$ & $0.2679\pm0.0428$ & $0.3166\pm0.1276$\end{tabular*}}\\
& Continued training & \multicolumn{6}{l}{\begin{tabular*}{0.73\textwidth}{@{\extracolsep{\fill}}ccccc@{}}$\mathbf{0.0577\pm0.0319}$ & $\mathbf{0.0617\pm0.0367}$ & $0.2180\pm0.0285$ & $\mathbf{0.2707\pm0.0306}$ & $\mathbf{0.3191\pm0.1880}$\end{tabular*}}\\
\hline
\multicolumn{8}{c}{\textbf{HSI Captioning}}\\
\hline
\textbf{Dataset} &
\textbf{Model} &
\textbf{BLEU-1$\uparrow$} &
\textbf{METEOR$\uparrow$} &
\textbf{ROUGE-L$\uparrow$} &
\textbf{CIDEr$\uparrow$} &
\textbf{BERTScore-F1$\uparrow$} &
\textbf{RemoteCLIP-Sim (RGB)$\uparrow$}\\
\hline

2018\_MDAS & RGB-only GIT
& $0.0000\pm0.0002$
& $0.0178\pm0.0090$
& $0.0486\pm0.0214$
& $0.0000\pm0.0000$
& $\mathbf{0.8183\pm0.0099}$
& $\mathbf{0.2466\pm0.0270}$\\

& FAHM+GIT
& $\mathbf{0.2918\pm0.0413}$
& $\mathbf{0.1966\pm0.0245}$
& $\mathbf{0.2008\pm0.0228}$
& $\mathbf{0.0275\pm0.0307}$
& $0.8066\pm0.0084$
& $0.2395\pm0.0143$\\

2024\_STER & RGB-only GIT
& $0.0001\pm0.0004$
& $0.0221\pm0.0095$
& $0.0585\pm0.0218$
& $0.0000\pm0.0000$
& $\mathbf{0.8204\pm0.0112}$
& $\mathbf{0.2777\pm0.0356}$\\

& FAHM+GIT
& $\mathbf{0.2617\pm0.0430}$
& $\mathbf{0.1742\pm0.0248}$
& $\mathbf{0.1941\pm0.0224}$
& $\mathbf{0.0149\pm0.0184}$
& $0.7981\pm0.0114$
& $0.2458\pm0.0183$\\

\hline\hline
\end{tabular}
\label{tab:hsi_generation_captioning_results}
\end{table*}

\subsubsection{VLM (M2+M5)}

\begin{table}[t]
\centering
\setlength{\tabcolsep}{1pt}
\renewcommand{\arraystretch}{1.12}
\caption{Human evaluation of HSI-VLM-generated captions from FAHM+GIT on 2018\_MDAS and 2024\_STER. Scores are reported as pooled median $[Q_1,Q_3]$ on a 0--5 scale. $N$ denotes the number of paired valid ratings, and MAE is the mean absolute difference between the two evaluators.}
\begin{tabular}{p{1.5cm}cccccc}
\hline\hline
& \multicolumn{3}{c}{\textbf{2018\_MDAS}} & \multicolumn{3}{c}{\textbf{2024\_STER}} \\
\cline{2-4}\cline{5-7}
\textbf{Criterion} & \shortstack{\textbf{Median}$\mathbf{[Q_1,Q_3]}$} & \textbf{$N$} & \textbf{MAE$\downarrow$} & \shortstack{\textbf{Median}$\mathbf{[Q_1,Q_3]}$} & \textbf{$N$} & \textbf{MAE$\downarrow$} \\
\hline
Factual accuracy & 3 [2, 4] & 100 & 1.44 & 2 [1, 4] & 100 & 2.08 \\
Hallucination avoidance & 3 [2, 4] & 100 & 2.13 & 2 [1, 4] & 100 & 2.16 \\
Land-cover correctness & 3 [3, 4] & 100 & 1.54 & 3 [2, 4] & 100 & 1.84 \\
Spatial correctness & 3 [2, 4] & 100 & 1.05 & 2 [1, 4] & 64 & 2.33 \\
\hline\hline
\end{tabular}
\label{tab:vlm_human_evaluation}
\end{table}

OFA-HSI provides paired HSI and long descriptions for hyperspectral vision--language modeling. We evaluate this capability through an HSI captioning baseline. Each sample contains a $256\times256$, 48-band HSI patch and its corresponding long description, following the same HSI representation used in the HSIGene experiments.

The baseline follows the HyperCap framework. FAHM~\cite{zhuang2025fahm} is used as the hyperspectral visual encoder, and GIT~\cite{wang2022git} is used as the autoregressive text decoder. To preserve spatial information, each HSI patch is divided into sixteen non-overlapping $64\times64$ regions. A shared FAHM encoder extracts one visual token from each region, producing 16 spatially ordered tokens for caption generation.

The model is trained for 300,000 steps on four NVIDIA A100 GPUs, and the checkpoint with the lowest validation loss is selected for evaluation. Caption quality is measured using BLEU-1~\cite{papineni2002bleu}, METEOR~\cite{banerjee2005meteor}, ROUGE-L~\cite{lin2004rouge}, CIDEr~\cite{vedantam2015cider}, BERTScore-F1~\cite{zhang2019bertscore}, and RemoteCLIP-Sim~\cite{liu2024remoteclip}. Table~\ref{tab:hsi_generation_captioning_results} reports the mean and standard deviation for each held-out test site. 
\new{To provide an interpretable non-oracle reference, we additionally evaluate the publicly available \texttt{microsoft/git-base-coco} model \cite{wang2022git} as a zero-shot RGB-only captioning baseline. This baseline receives only the corresponding RGB patch during inference; the held-out reference captions are stored separately and are accessed only after all predictions have been generated for metric computation. Thus, the comparison does not use test captions as inference inputs or retrieve candidate outputs from the test references.}

The relatively stable BERTScore-F1 and RemoteCLIP-Sim values indicate that the generated captions retain part of the scene-level semantic content. However, the lower lexical-overlap scores, especially CIDEr, indicate that the baseline struggles to reproduce the detailed content and language structure of the long reference descriptions. The lower lexical scores on 2024\_STER also suggest reduced generalization across sites, although its RemoteCLIP-Sim remains comparable to that of 2018\_MDAS. \new{The RGB-only GIT baseline provides additional context for interpreting these metrics. Its zero-shot predictions are typically concise generic captions, and consequently show very limited overlap with the long-form references. In contrast, FAHM+GIT achieves substantially higher lexical-overlap scores on both sites, indicating much greater coverage of the detailed long-form reference descriptions.}

\new{Interestingly, the RGB-only GIT baseline achieves slightly higher BERTScore-F1 and RemoteCLIP-Sim than FAHM+GIT. This apparent discrepancy is consistent with the different properties measured by the metrics. Short generic captions can preserve broad scene semantics and therefore obtain competitive embedding-based similarity, while still omitting much of the object, spatial, and descriptive content contained in the long references. Conversely, BLEU-1, METEOR, ROUGE-L, and CIDEr are more sensitive to reference-content coverage and lexical agreement and therefore strongly penalize such abbreviated predictions. RemoteCLIP-Sim should additionally be interpreted specifically as RGB-visible image--text semantic alignment rather than evidence of hyperspectral or spectral-language grounding, because it is computed against the corresponding RGB visualization. These complementary results therefore motivate interpreting the automatic metrics jointly rather than treating any single metric as a complete measure of caption quality.}

\new{Using the same evaluation criteria as those applied to the ChatGPT5.6 Luna-generated captions, we further conducted an independent human assessment of the VLM-generated descriptions. The results in Table \ref{tab:vlm_human_evaluation} suggest that the model can capture broad land-cover categories but remains limited in descriptive detail and linguistic coherence, highlighting the ongoing challenges of hyperspectral vision-language modeling. Land-cover correctness received the highest median score (3/5), suggesting that the model can partially capture broad scene-level land-cover categories. However, factual accuracy, hallucination avoidance, and spatial correctness all received median scores of 2/5, indicating substantial room for improvement in the reliability and spatial grounding of generated descriptions. Together with the automatic evaluation, the human assessment is particularly important for distinguishing concise but semantically plausible captions from descriptions that provide more complete and spatially detailed scene coverage.}

This experiment is intended to provide an initial reference rather than a strong VLM for HSI captioning. The baseline model results demonstrate that OFA-HSI can support direct learning between hyperspectral observations and natural-language descriptions, while also showing the need for visual encoders and language decoders designed specifically for long-form HSI scene understanding. \new{The comparison with the RGB-only non-oracle baseline further shows that improved long-form reference coverage should not be conflated with stronger performance on every semantic similarity metric. Rather, the results indicate complementary strengths: generic RGB captioning preserves broad scene-level semantics, whereas the HSI-based FAHM+GIT model better reproduces the richer content represented in the long-form OFA-HSI descriptions.}

\subsection{Downstream Benchmarking}

\new{To evaluate the utility of OFA-HSI for downstream applications, we construct benchmarks for HSI classification (M1+M2+M4), multimodal fusion (M1+M2+M3), MSI-to-HSI reconstruction (M2+M3), and image enhancement (M1+M2). These tasks cover semantic understanding, spectral analysis, cross-modal reconstruction, and spatial enhancement.}

\subsubsection{HSI Classification (M1+M2+M4)}

\new{HSI classification evaluates the transferability of pretrained spectral--spatial representations to land-cover recognition. We construct a few-shot benchmark on 2018\_MDAS and 2024\_STER using their pixel-level land-cover annotations. For each class, 20 spatially contiguous labeled pixels are used for training. All remaining labeled pixels are used for testing. We repeat the experiment with seeds 42 and 123, and use the same support and test masks for all methods under each seed. The input patch size is $9\times9\times216$, the batch size is 16, and all models are fine-tuned for 800 epochs. Results are reported as mean $\pm$ standard deviation over the two seeds. We compare three pretrained HSI models: HyperSL-FS, HyperSIGMA, and SpectralEarth. All models use the harmonized 216-band input. HyperSL-FS additionally uses the corresponding band-center wavelengths. HyperSIGMA is configured with 216 input channels. SpectralEarth directly takes the 216-band cubes, with its spatial positional embedding adapted to the downstream patch size when needed. Each model is initialized from its released pretrained checkpoint and fully fine-tuned using the same few-shot protocol.}

\new{Table~\ref{tab:hsi_downstream_results} reports the few-shot classification results on 2018\_MDAS and 2024\_STER. SpectralEarth consistently outperforms the other methods across all six metrics on both test scenes, demonstrating strong and stable transferability under limited-label supervision. In contrast, HyperSIGMA and HyperSL-FS exhibit scene-dependent performance, with their relative rankings changing between the two datasets. HyperSIGMA also shows greater variability across repeated runs, particularly on STER. These results highlight substantial differences in the transferability and stability of pretrained HSI representations under the same 216-band input and spatially concentrated few-shot sampling protocol.}

\begin{table*}[t]
\centering
\footnotesize
\setlength{\tabcolsep}{2.1pt}
\renewcommand{\arraystretch}{1.05}
\newcommand{\hsiMeanStd}[2]{\mbox{\scriptsize $#1\!\pm\!#2$}}
\caption{\new{Quantitative evaluation results on the HSI classification, Unmixing, HSI--MSI fusion, and MSI-to-HSI reconstruction benchmarks. Values with repeated runs are reported as mean $\pm$ standard deviation.}}
\label{tab:hsi_downstream_results}
\label{tab:hsi_classification_segmentation_results}
\label{tab:hsi_fusion_msi2hsi_results}
\resizebox{\textwidth}{!}{%
\begin{tabular}{@{}llcccccc@{}}
\hline\hline
\multicolumn{8}{c}{\textbf{HSI Classification}} \\
\hline
\textbf{Dataset} & \textbf{Model} & \textbf{OA$\uparrow$} & \textbf{AA$\uparrow$} & \textbf{Kappa$\uparrow$} & \textbf{mIoU$\uparrow$} & \textbf{Macro-F1$\uparrow$} & \textbf{Weighted-F1$\uparrow$} \\
\hline
2018\_MDAS & HyperSL-FS & \hsiMeanStd{0.2896}{0.0158} & \hsiMeanStd{0.4119}{0.1069} & \hsiMeanStd{0.0897}{0.0468} & \hsiMeanStd{0.1262}{0.0370} & \hsiMeanStd{0.2039}{0.0553} & \hsiMeanStd{0.3124}{0.0397} \\
 & HyperSIGMA & \hsiMeanStd{0.4519}{0.0336} & \hsiMeanStd{0.5182}{0.0334} & \hsiMeanStd{0.2490}{0.0379} & \hsiMeanStd{0.2121}{0.0234} & \hsiMeanStd{0.3001}{0.0120} & \hsiMeanStd{0.5292}{0.0302} \\
 & SpectralEarth & \hsiMeanStd{\mathbf{0.5585}}{0.0647} & \hsiMeanStd{\mathbf{0.5295}}{0.0418} & \hsiMeanStd{\mathbf{0.3275}}{0.0509} & \hsiMeanStd{\mathbf{0.2284}}{0.0539} & \hsiMeanStd{\mathbf{0.3309}}{0.0640} & \hsiMeanStd{\mathbf{0.6020}}{0.0487} \\
\noalign{\vskip 1pt}
2024\_STER & HyperSL-FS & \hsiMeanStd{0.4508}{0.0122} & \hsiMeanStd{0.4624}{0.0295} & \hsiMeanStd{0.3778}{0.0254} & \hsiMeanStd{0.1709}{0.0226} & \hsiMeanStd{0.2394}{0.0274} & \hsiMeanStd{0.5302}{0.0016} \\
 & HyperSIGMA & \hsiMeanStd{0.3493}{0.1306} & \hsiMeanStd{0.4098}{0.0562} & \hsiMeanStd{0.2759}{0.1195} & \hsiMeanStd{0.1268}{0.0326} & \hsiMeanStd{0.1938}{0.0364} & \hsiMeanStd{0.4232}{0.1405} \\
 & SpectralEarth & \hsiMeanStd{\mathbf{0.5186}}{0.0173} & \hsiMeanStd{\mathbf{0.5095}}{0.0149} & \hsiMeanStd{\mathbf{0.4423}}{0.0083} & \hsiMeanStd{\mathbf{0.1921}}{0.0030} & \hsiMeanStd{\mathbf{0.2629}}{0.0117} & \hsiMeanStd{\mathbf{0.5956}}{0.0148} \\
\hline

\multicolumn{8}{c}{\textbf{HSI Spectral Unmixing}} \\
\hline
\textbf{Dataset} & \textbf{Model}
& \textbf{aRMSE$\downarrow$}
& \textbf{aMAE$\downarrow$}
& \textbf{aSAM ($^\circ$)$\downarrow$}
& \textbf{rRMSE$\downarrow$}
& \textbf{rMAE$\downarrow$}
& \textbf{rSAM ($^\circ$)$\downarrow$} \\
\hline
MDAS-sub1 & CNNAEU
& \hsiMeanStd{0.2840}{0.0046}
& \hsiMeanStd{0.1874}{0.0032}
& \hsiMeanStd{48.8619}{1.0893}
& \hsiMeanStd{\mathbf{0.0307}}{0.0008}
& \hsiMeanStd{\mathbf{0.0225}}{0.0012}
& \hsiMeanStd{7.4948}{0.2837} \\
& EndNet
& \hsiMeanStd{\mathbf{0.2759}}{0.0006}
& \hsiMeanStd{\mathbf{0.1585}}{0.0004}
& \hsiMeanStd{\mathbf{45.1314}}{0.0963}
& \hsiMeanStd{0.0753}{0.0007}
& \hsiMeanStd{0.0568}{0.0002}
& \hsiMeanStd{\mathbf{7.4496}}{0.0566} \\
\noalign{\vskip 1pt}
MDAS-sub2 & CNNAEU
& \hsiMeanStd{\mathbf{0.2871}}{0.0182}
& \hsiMeanStd{0.1872}{0.0136}
& \hsiMeanStd{48.8556}{4.2867}
& \hsiMeanStd{\mathbf{0.0321}}{0.0033}
& \hsiMeanStd{\mathbf{0.0245}}{0.0034}
& \hsiMeanStd{\mathbf{8.0109}}{0.5797} \\
& EndNet
& \hsiMeanStd{0.2873}{0.0171}
& \hsiMeanStd{\mathbf{0.1683}}{0.0125}
& \hsiMeanStd{\mathbf{48.2507}}{3.4081}
& \hsiMeanStd{0.0838}{0.0072}
& \hsiMeanStd{0.0632}{0.0040}
& \hsiMeanStd{8.8259}{0.9828} \\
\noalign{\vskip 1pt}
MDAS-sub3 & CNNAEU
& \hsiMeanStd{0.2886}{0.0077}
& \hsiMeanStd{0.1918}{0.0072}
& \hsiMeanStd{49.6430}{2.6896}
& \hsiMeanStd{\mathbf{0.0357}}{0.0013}
& \hsiMeanStd{\mathbf{0.0272}}{0.0007}
& \hsiMeanStd{7.7684}{0.4176} \\
& EndNet-R
& \hsiMeanStd{\mathbf{0.2859}}{0.0011}
& \hsiMeanStd{\mathbf{0.1660}}{0.0015}
& \hsiMeanStd{\mathbf{46.5882}}{0.5828}
& \hsiMeanStd{0.0770}{0.0152}
& \hsiMeanStd{0.0577}{0.0145}
& \hsiMeanStd{\mathbf{7.1958}}{0.1703} \\
\hline
\multicolumn{8}{c}{\textbf{HSI--MSI Fusion}} \\
\hline
\textbf{Dataset} & \textbf{Model} & \textbf{Spatial CC$\uparrow$} & \textbf{Spectral CC$\uparrow$} & \textbf{mPSNR$\uparrow$} & \textbf{mSSIM$\uparrow$} & \textbf{SAM ($^\circ$)$\downarrow$} & \textbf{ERGAS$\downarrow$} \\
\hline
2018\_MDAS & UCGAN & \hsiMeanStd{0.7008}{0.0030} & \hsiMeanStd{0.3652}{0.0164} & \hsiMeanStd{25.0008}{0.0627} & \hsiMeanStd{0.5006}{0.0025} & \hsiMeanStd{55.8968}{2.2585} & \hsiMeanStd{190.8616}{18.9195} \\
 & sSRPNet & \hsiMeanStd{\mathbf{0.7328}}{0.0005} & \hsiMeanStd{\mathbf{0.9222}}{0.0002} & \hsiMeanStd{\mathbf{25.8724}}{0.0292} & \hsiMeanStd{0.5158}{0.0008} & \hsiMeanStd{\mathbf{8.5420}}{0.1019} & \hsiMeanStd{\mathbf{12.3658}}{0.0676} \\
 & HySure & \hsiMeanStd{0.6885}{0.0000} & \hsiMeanStd{0.9023}{0.0000} & \hsiMeanStd{24.7874}{0.0000} & \hsiMeanStd{\mathbf{0.5434}}{0.0000} & \hsiMeanStd{10.6415}{0.0000} & \hsiMeanStd{14.3883}{0.0000} \\
\noalign{\vskip 1pt}
2024\_STER\\($>30$ days) & UCGAN & \hsiMeanStd{0.3195}{0.0051} & \hsiMeanStd{0.2730}{0.0021} & \hsiMeanStd{22.9367}{0.0849} & \hsiMeanStd{0.7141}{0.0031} & \hsiMeanStd{50.4945}{0.2476} & \hsiMeanStd{42.2326}{0.2573} \\
 & sSRPNet & \hsiMeanStd{0.3286}{0.0086} & \hsiMeanStd{\mathbf{0.8783}}{0.0019} & \hsiMeanStd{\mathbf{23.5246}}{0.0227} & \hsiMeanStd{\mathbf{0.7286}}{0.0002} & \hsiMeanStd{\mathbf{9.7246}}{0.0383} & \hsiMeanStd{\mathbf{10.1962}}{0.0951} \\
 & HySure & \hsiMeanStd{\mathbf{0.6351}}{0.0000} & \hsiMeanStd{0.8749}{0.0000} & \hsiMeanStd{22.7633}{0.0000} & \hsiMeanStd{0.5816}{0.0000} & \hsiMeanStd{11.2785}{0.0000} & \hsiMeanStd{14.0058}{0.0000} \\
\hline

\multicolumn{8}{c}{\textbf{MSI-to-HSI Reconstruction (all training pairs)}} \\
\hline
\textbf{Dataset} & \textbf{Model} & \textbf{SAM ($^\circ$)$\downarrow$} & \textbf{RMSE$\downarrow$} & \textbf{MAE$\downarrow$} & \textbf{PSNR$\uparrow$} & \textbf{MRAE$\downarrow$} & \textbf{SSIM$\uparrow$} \\
\hline
2018\_MDAS & Linear & \hsiMeanStd{16.3701}{0.2793} & \hsiMeanStd{0.0771}{0.0003} & \hsiMeanStd{0.0551}{0.0001} & \hsiMeanStd{22.2644}{0.0335} & \hsiMeanStd{0.5284}{0.0135} & \hsiMeanStd{0.4952}{0.0093} \\
 & MST++ & \hsiMeanStd{12.6526}{0.7345} & \hsiMeanStd{0.0821}{0.0093} & \hsiMeanStd{0.0576}{0.0078} & \hsiMeanStd{21.7424}{0.9898} & \hsiMeanStd{0.3871}{0.0294} & \hsiMeanStd{0.5785}{0.0358} \\
 & UALNet & \hsiMeanStd{\mathbf{12.1167}}{0.1239} & \hsiMeanStd{\mathbf{0.0714}}{0.0024} & \hsiMeanStd{\mathbf{0.0490}}{0.0016} & \hsiMeanStd{\mathbf{22.9304}}{0.2880} & \hsiMeanStd{\mathbf{0.3727}}{0.0022} & \hsiMeanStd{\mathbf{0.6184}}{0.0078} \\
\noalign{\vskip 1pt}
\shortstack[l]{2024\_STER\\($>30$ days)} & Linear & \hsiMeanStd{9.6017}{0.2587} & \hsiMeanStd{0.0622}{0.0003} & \hsiMeanStd{0.0451}{0.0001} & \hsiMeanStd{24.1287}{0.0483} & \hsiMeanStd{0.1749}{0.0017} & \hsiMeanStd{0.8454}{0.0018} \\
 & MST++ & \hsiMeanStd{5.1271}{0.5163} & \hsiMeanStd{0.0568}{0.0091} & \hsiMeanStd{0.0384}{0.0066} & \hsiMeanStd{24.9692}{1.4006} & \hsiMeanStd{0.1440}{0.0243} & \hsiMeanStd{0.8735}{0.0180} \\
 & UALNet & \hsiMeanStd{\mathbf{3.8246}}{0.2056} & \hsiMeanStd{\mathbf{0.0437}}{0.0027} & \hsiMeanStd{\mathbf{0.0313}}{0.0029} & \hsiMeanStd{\mathbf{27.1946}}{0.5435} & \hsiMeanStd{\mathbf{0.1174}}{0.0105} & \hsiMeanStd{\mathbf{0.8903}}{0.0040} \\
\hline

\multicolumn{8}{c}{\textbf{MSI-to-HSI Reconstruction (training-pair temporal gap $<30$ days)}} \\
\hline
\textbf{Dataset} & \textbf{Model} & \textbf{SAM ($^\circ$)$\downarrow$} & \textbf{RMSE$\downarrow$} & \textbf{MAE$\downarrow$} & \textbf{PSNR$\uparrow$} & \textbf{MRAE$\downarrow$} & \textbf{SSIM$\uparrow$} \\
\hline
2018\_MDAS & Linear & \hsiMeanStd{17.0785}{0.2069} & \hsiMeanStd{0.0783}{0.0004} & \hsiMeanStd{0.0564}{2.8\mathrm{e}{-5}} & \hsiMeanStd{22.1197}{0.0407} & \hsiMeanStd{0.5496}{0.0134} & \hsiMeanStd{0.4821}{0.0096} \\
 & MST++ & \hsiMeanStd{12.3308}{0.0735} & \hsiMeanStd{0.0837}{0.0043} & \hsiMeanStd{0.0595}{0.0033} & \hsiMeanStd{21.5461}{0.4469} & \hsiMeanStd{0.4024}{0.0092} & \hsiMeanStd{0.5808}{0.0134} \\
 & UALNet & \hsiMeanStd{\mathbf{11.8558}}{0.1277} & \hsiMeanStd{\mathbf{0.0690}}{0.0022} & \hsiMeanStd{\mathbf{0.0469}}{0.0015} & \hsiMeanStd{\mathbf{23.2239}}{0.2796} & \hsiMeanStd{\mathbf{0.3752}}{0.0107} & \hsiMeanStd{\mathbf{0.6307}}{0.0005} \\
\noalign{\vskip 1pt}
\shortstack[l]{2024\_STER\\($>30$ days)} & Linear & \hsiMeanStd{10.4406}{0.4297} & \hsiMeanStd{0.0646}{0.0014} & \hsiMeanStd{0.0471}{0.0009} & \hsiMeanStd{23.7908}{0.1921} & \hsiMeanStd{0.1857}{0.0009} & \hsiMeanStd{0.8367}{3.8\mathrm{e}{-5}} \\
 & MST++ & \hsiMeanStd{\mathbf{3.5080}}{0.0315} & \hsiMeanStd{\mathbf{0.0321}}{0.0003} & \hsiMeanStd{\mathbf{0.0217}}{0.0001} & \hsiMeanStd{\mathbf{29.8734}}{0.0798} & \hsiMeanStd{\mathbf{0.0873}}{0.0004} & \hsiMeanStd{\mathbf{0.9132}}{0.0015} \\
 & UALNet & \hsiMeanStd{3.9502}{0.4893} & \hsiMeanStd{0.0364}{0.0033} & \hsiMeanStd{0.0259}{0.0023} & \hsiMeanStd{28.7972}{0.7967} & \hsiMeanStd{0.1049}{0.0077} & \hsiMeanStd{0.9010}{0.0073} \\
\hline\hline

\end{tabular}%
}
\end{table*}

\begin{figure*}[t]
	\centering
	\includegraphics[width=1\linewidth]{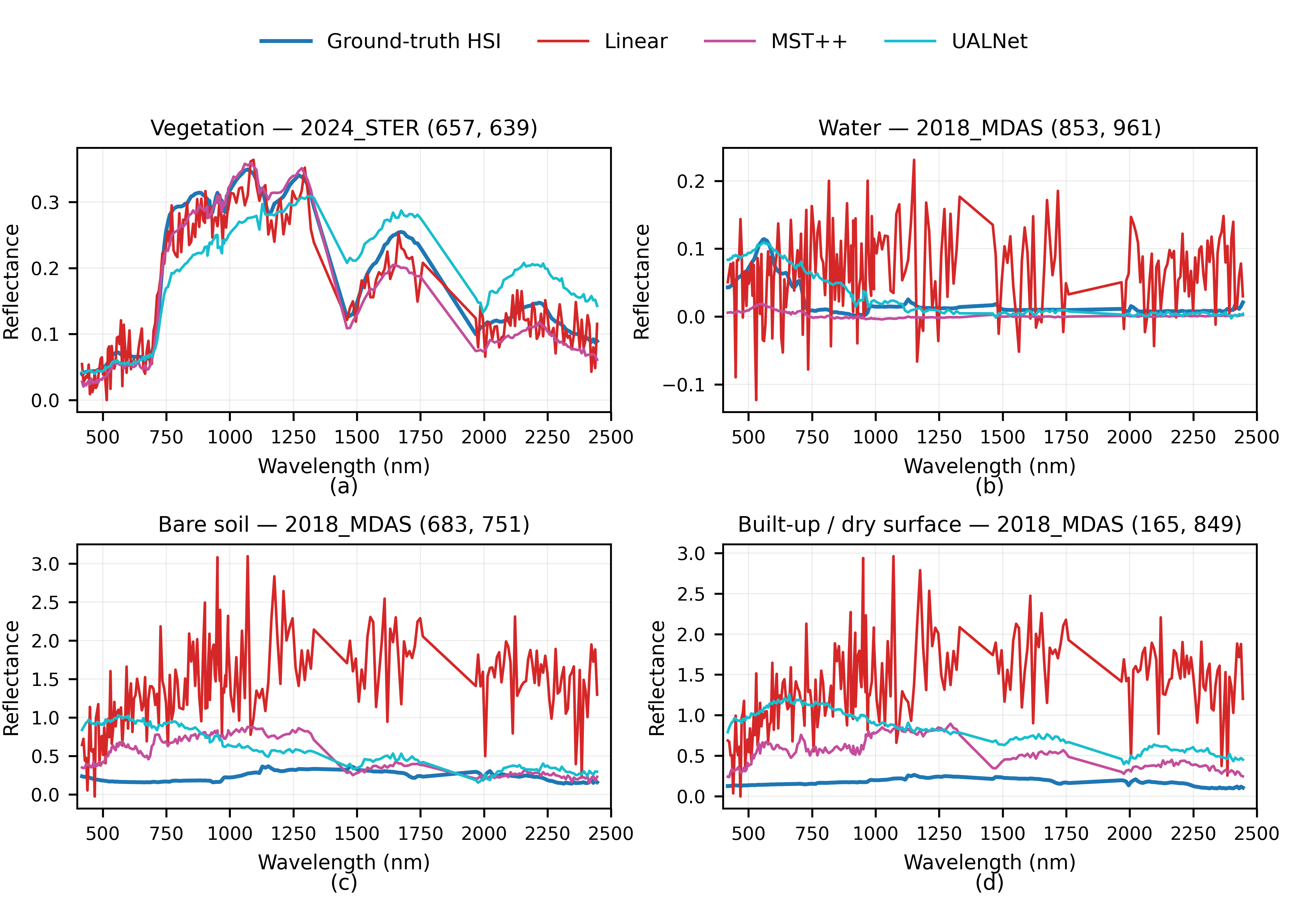}
	\caption{\new{Wavelength-resolved comparison of MSI-to-HSI reconstruction results for representative (a) vegetation, (b) water, (c) bare soil, and (d) built-up pixels. The spectral reflectance curves reconstructed by Linear, MST++, and UALNet are compared with the ground-truth HSI spectra. The results illustrate differences in spectral reconstruction accuracy across land-cover types, particularly the preservation of vegetation spectral features and the reconstruction of low-reflectance water spectra.}}
	\label{fig:spec}
\end{figure*}

\subsubsection{Land-cover Reference Unmixing (M1+M2, MDAS Manual References)}
\new{We evaluate hyperspectral unmixing on three manually annotated subsets of the 2018 MDAS dataset \cite{mdashu2023}. Each subset contains six land cover classes: pavement, low vegetation, soil, tree, roof, and water. We follow the method in the original MDAS paper to convert the manual annotations into abundance maps at 10 m resolution. These maps are used as reference abundances for evaluation rather than measured physical abundances. We compare CNNAEU~\cite{palsson2020cnnaeu} and EndNet~\cite{ozkan2018endnet}. Both models are trained on the 216-band 10 m HSI without reference endmembers or abundance labels. CNNAEU is trained for 320 epochs (5,440 updates) and EndNet for 40 epochs (2,520 updates). We use two random seeds (42 and 123) and add a relative reflectance reconstruction loss with weight 2.0. Predicted abundance components are matched to the reference categories using Hungarian matching for evaluation only. We report three abundance metrics (aRMSE, aMAE, and aSAM) and three HSI reconstruction metrics (rRMSE, rMAE, and rSAM). Lower values are better for all metrics. EndNet achieves lower aMAE and aSAM on all three subsets. CNNAEU gives lower rRMSE and rMAE on all three subsets. For rSAM, EndNet performs better on two subsets, while CNNAEU performs better on one. These results show that lower reconstruction errors do not always lead to better abundance estimates.}

\subsubsection{Multimodal Fusion (M1+M2+M3)}

\new{OFA-HSI provides spatially aligned LR-HSI, HR-HSI, and MSI observations for hyperspectral--multispectral fusion. We reconstruct a 10\,m, 216-band HSI from a 30\,m LR-HSI and a 10\,m Sentinel-2 MSI. The 10\,m HSI is used only as the reference for evaluation. We compare three unsupervised models UCGAN~\cite{zhou2022ucgan}, sSRPNet~\cite{he2023ssrpnet}, and HySure~\cite{simoes2015hysure}. UCGAN is trained for 30k iterations with a batch size of 1. sSRPNet follows its two-stage self-supervised procedure, with 550 iterations in Stage U and 200 iterations in Stage D, also with a batch size of 1. HySure is included as a model-based fusion baseline and does not require learned training. All methods use the same LR-HSI, MSI, valid-data masks, and test regions. We report spatial correlation coefficient, spectral correlation coefficient, mean PSNR, mean SSIM, SAM, and ERGAS. Table~\ref{tab:hsi_downstream_results} shows clear differences among the three methods. On 2018\_MDAS, sSRPNet obtains the best spatial and spectral correlation, mPSNR, SAM, and ERGAS. HySure gives the highest mSSIM. On 2024\_STER, HySure achieves the highest spatial correlation of 0.6351, while sSRPNet performs best on the other five metrics. In particular, sSRPNet reaches a spectral correlation of 0.8783 and a SAM of $9.7246^\circ$. These results show that the methods emphasize different aspects of fusion quality. HySure preserves strong spatial consistency, whereas sSRPNet provides a better overall balance between spectral fidelity and reconstruction accuracy.}

\subsubsection{MSI-to-HSI Reconstruction (M2+M3)}

\new{We design MSI-to-HSI reconstruction experiment as a mapping from 10-band Sentinel-2 imagery to spatially aligned 216-band HSI at 10\,m resolution. Both input and target patches have a spatial size of $64\times64$. We evaluate two training sets on three training-from-scratch models. The first uses all available training pairs, while the second retains only those with a temporal gap of less than 30 days. Both settings are evaluated on 2018\_MDAS and 2024\_STER. 2024\_STER has a test-pair temporal gap of more than 30 days. We compare a $1\times1$ linear convolution baseline, MST++~\cite{cai2022mst++}, and UALNet~\cite{young2026ualnet}. All models are trained from scratch with seeds 42 and 123. The models retain their own training configurations. With all training pairs, the Linear model is trained for 1,605 updates with a batch size of 128, MST++ for 21,430 updates with a batch size of 32, and UALNet for 85,725 PriorNet updates followed by 171,450 main-network updates with a batch size of 4. For the temporal-gap subset, the corresponding numbers are 1,398 updates for Linear, 18,670 for MST++, and 74,705 PriorNet plus 149,410 main-network updates for UALNet. We report SAM, RMSE, MAE, PSNR, MRAE, and SSIM. As shown in Table~\ref{tab:hsi_downstream_results}, UALNet consistently achieves the best performance across all six metrics on both test sites when trained with all available pairs. Restricting the training data to temporally closer pairs leads to different improvements across models and scenes. On MDAS, UALNet maintains its overall advantage, with modest improvements in reconstruction accuracy. On STER, MST++ benefits substantially from the temporal constraint and outperforms the other methods across all metrics, despite the longer temporal gap in the test pair. These findings suggest that temporal alignment in training data can benefit spectral reconstruction, although its effectiveness depends on the model and scene characteristics. Since temporal filtering also changes the training data composition, the observed gains cannot be attributed solely to reduced temporal differences. Figure~\ref{fig:spec} presents representative wavelength-resolved reconstruction results across four land-cover types.}

\subsubsection{Image Enhancement (M1+M2)}

The 1\,m, 216-band HSI in OFA-HSI supports controlled image enhancement experiments. We evaluate two tasks: HSI denoising and $4\times$ HSI super-resolution. Ten training sites are used for fine-tuning, while the predefined test regions are excluded from training.

\textit{HSI denoising.}
\new{We add synthetic noise to the clean 1\,m HSI and use the original image as the reconstruction target. We fine-tune HyperSIGMA~\cite{wang2025hypersigma}, QRNN3D~\cite{wei2021qrnn3d}, and HSDT-L~\cite{lai2023hsdt}. All three models are initialized from pretrained weights and fine-tuned for 2,500 updates with a batch size of 8. The input patches have a size of $256\times256\times216$. Performance is evaluated using PSNR, SSIM, SAM, RMSE, and correlation coefficient. QRNN3D gives the best results on both test scenes. HSDT-L ranks second on most metrics, while all three methods substantially improve over the noisy input.}

\textit{HSI super-resolution.}
\new{We construct a $4\times$ super-resolution task from 4\,m to 1\,m. The original 1\,m HSI is used as the target, and the 4\,m input is generated using a fixed degradation process. We compare bicubic interpolation, fine-tuned EigenSR~\cite{su2025eigensr}, and HyperSIGMA~\cite{wang2025hypersigma}. Bicubic interpolation requires no training. EigenSR and HyperSIGMA are initialized from pretrained weights and fine-tuned for 1,070 optimizer updates with a batch size of 8. All methods use the same $256\times256\times216$ target patches and test regions. EigenSR achieves the best result on all five metrics for both scenes. Bicubic interpolation remains a strong baseline, while HyperSIGMA performs worse on most reconstruction metrics. }

The denoising and super-resolution results show that OFA-HSI can support controlled evaluation of both spectral-quality restoration and spatial-resolution enhancement using the same 216-band HSI representation.

\begin{table*}[t]
\centering
\setlength{\tabcolsep}{5.5pt}
\renewcommand{\arraystretch}{1.15}
\caption{\new{Quantitative evaluation results on the HSI super-resolution and denoising benchmarks. Results are reported as the mean $\pm$ standard deviation across different image patches.}}
\begin{tabular}{p{1.5cm}p{1.5cm}ccccc}
\hline\hline
\multicolumn{7}{c}{\textbf{HSI Super-Resolution (SR)}}\\
\hline
\textbf{Dataset} & \textbf{Model} & \textbf{PSNR$\uparrow$} & \textbf{SSIM$\uparrow$} & \textbf{SAM ($^\circ$)$\downarrow$} & \textbf{RMSE$\downarrow$} & \textbf{CC$\uparrow$}\\
\hline
2018\_MDAS & Bicubic & $36.6812\pm2.5409$ & $0.9323\pm0.0235$ & $2.7045\pm0.8887$ & $0.0179\pm0.0044$ & $0.9780\pm0.0073$\\
& EigenSR & $\mathbf{38.5056\pm2.6537}$ & $\mathbf{0.9529\pm0.0162}$ & $\mathbf{2.4762\pm0.8260}$ & $\mathbf{0.0148\pm0.0037}$ & $\mathbf{0.9851\pm0.0054}$\\
& HyperSIGMA & $35.4725\pm1.8882$ & $0.9368\pm0.0181$ & $4.7583\pm0.7677$ & $0.0210\pm0.0030$ & $0.9785\pm0.0060$\\
\hline
2024\_STER & Bicubic & $37.7001\pm1.7525$ & $0.8811\pm0.0356$ & $1.2982\pm0.3603$ & $0.0147\pm0.0029$ & $0.9580\pm0.0204$\\
& EigenSR & $\mathbf{38.2522\pm1.7880}$ & $\mathbf{0.8950\pm0.0328}$ & $\mathbf{1.2246\pm0.3445}$ & $\mathbf{0.0138\pm0.0028}$ & $\mathbf{0.9627\pm0.0189}$\\
& HyperSIGMA & $35.4476\pm1.2192$ & $0.8831\pm0.0324$ & $2.1621\pm0.1698$ & $0.0194\pm0.0024$ & $0.9559\pm0.0207$\\
\hline
\multicolumn{7}{c}{\textbf{HSI Denoising}}\\
\hline
\textbf{Dataset} & \textbf{Model} & \textbf{PSNR$\uparrow$} & \textbf{SSIM$\uparrow$} & \textbf{SAM ($^\circ$)$\downarrow$} & \textbf{RMSE$\downarrow$} & \textbf{CC$\uparrow$}\\
\hline
2018\_MDAS & Noisy & $15.3419\pm2.1808$ & $0.2011\pm0.0537$ & $39.2927\pm6.2308$ & $0.1770\pm0.0505$ & $0.5260\pm0.1269$\\
& HyperSIGMA & $29.1889\pm1.4652$ & $0.6876\pm0.0985$ & $11.1248\pm4.4557$ & $0.0352\pm0.0062$ & $0.9555\pm0.0234$\\
& QRNN3D & $\mathbf{35.1329\pm3.4888}$ & $\mathbf{0.9110\pm0.0718}$ & $\mathbf{6.0093\pm5.0254}$ & $\mathbf{0.0192\pm0.0093}$ & $\mathbf{0.9869\pm0.0134}$\\
& HSDT-L & $32.0345\pm2.7379$ & $0.8880\pm0.0612$ & $7.5045\pm4.8437$ & $0.0264\pm0.0098$ & $0.9829\pm0.0112$\\
\hline
2024\_STER & Noisy & $15.2723\pm1.3480$ & $0.1514\pm0.0302$ & $30.5359\pm4.5434$ & $0.1746\pm0.0311$ & $0.4892\pm0.0891$\\
& HyperSIGMA & $29.5655\pm1.1251$ & $0.6118\pm0.0772$ & $6.2548\pm1.0743$ & $0.0335\pm0.0045$ & $0.9519\pm0.0180$\\
& QRNN3D & $\mathbf{34.6940\pm2.3719}$ & $\mathbf{0.9072\pm0.0418}$ & $\mathbf{3.0222\pm0.9485}$ & $\mathbf{0.0192\pm0.0062}$ & $\mathbf{0.9868\pm0.0097}$\\
& HSDT-L & $32.8487\pm2.1767$ & $0.8856\pm0.0397$ & $3.6815\pm1.3982$ & $0.0236\pm0.0074$ & $0.9855\pm0.0085$\\
\hline\hline
\end{tabular}
\label{tab:hsi_sr_denoising_results}
\end{table*}

\section{Discussion and Future Perspectives}

Experiments on OFA-HSI suggest that increasing the scale of unimodal HSI alone is not sufficient to address the main bottlenecks in hyperspectral learning. The generative and vision-language experiments show that aligned relationships across spatial resolutions, sensing modalities, semantic labels, and textual descriptions provide additional supervision beyond data volume alone. Continued training on OFA-HSI consistently improves HSIGene under both text and spatial conditions, demonstrating the value of paired multimodal data for generative modeling. \new{In contrast, continued training on two datasets shows distinct trends in its spatial and spectral branches, suggesting that increasing the scale of pretraining data does not automatically guarantee consistent adaptation or cross-domain generalization. The comparison of the two datasets also shows new findings. First, future pretraining methods could use semantic information in addition to spectral reconstruction. This may help models learn features that are useful for land cover classification. Second, shifting from data-scale-driven to data-composition-driven learning. Larger training sets are not necessarily the most effective solution for every region. The diversity of seasons, materials, and sensors within the pre-training data may be more significant than simply increasing the number of patches. The evaluated models show different strengths across tasks and test scenes. No single model was evaluated on all tasks. These results highlight the need for further research into models capable of handling multiple HSI tasks. For hyperspectral foundation models, the stability of a model across diverse sensors and land-cover types is arguably more important than achieving the highest overall accuracy (OA) on a single, conventional benchmark.}

The downstream benchmarks further show that \new{none of the models evaluated in this study uses all five modalities together. The evaluated task-specific methods exhibit heterogeneous performance across different benchmark tasks.} Task-specific methods remain competitive or superior across several low-level tasks, whereas pretrained models show advantages in multi-task and cross-scene adaptation. These results suggest that general pretrained representations still need to be combined with task-specific decoders, optimization objectives, and physical constraints.

OFA-HSI is a compositional multimodal data infrastructure that enables the study of one-for-all hyperspectral learning. Its value lies not only in the number of HSI samples, but also in the multi-level correspondences among spectral, spatial, and semantic information. Different combinations of the five modalities can define self-supervised learning, vision-language modeling, conditional generation, classification, fusion, reconstruction, and image enhancement tasks. This compositional design allows multiple learning problems to be studied within the same data framework.

The current release represents the first stage of OFA-HSI rather than an exhaustive benchmark for all hyperspectral applications. The present experiments evaluate individual modality combinations and tasks separately. Developing a unified model that can handle missing modalities, sensor-dependent spectral responses, different spatial resolutions, temporal gaps, and multiple task instructions remains an open challenge. Future releases will extend the current data archive with additional manually verified semantic labels, object-level annotations, physical parameters, and task-specific references. The long-term goal is to develop OFA-HSI into an extensible dataset and benchmark series for training, adapting, and evaluating hyperspectral and multimodal foundation models.

\section*{Acknowledgment}

This work is jointly supported by the German Federal
Ministry for Economic Affairs and Climate Action in the
framework of the “national center of excellence ML4Earth”
(Grant 50EE2201C), by “ThinkingEarth—Copernicus
Foundation Models for a Thinking Earth” (Grant Agreement
101130544), by the Science and Technology Development Fund - International Collaborative Research, Macao SAR (0001/2025/AIJ), and by the Munich Center for Machine Learning. The corresponding author is Xiao Xiang Zhu.

\section*{Author Biography}
\small

\textbf{Sirui Wang} (sirui.wang@tum.de) received the B.Sc. degree in remote sensing from Shandong University of Science and Technology, China, in 2021, and the M.Sc. degree from the Technical University of Munich (TUM), Germany, in 2023. She is currently a Ph.D. student with the Chair of Data Science in Earth Observation (SiPEO), TUM. Her research interests include hyperspectral image analysis, generative AI, and remote sensing.

\textbf{Jiang He} (jiang.he@tum.de) received the B.S. degree in remote sensing from Southwest Jiaotong University, China, in 2018, and the Ph.D. degree from Wuhan University, China. He is currently a postdoctoral researcher at TUM. His research interests include hyperspectral super-resolution, image fusion, and remote sensing image processing.

\textbf{Zhenghang Yuan} (zhenghang.yuan@tum.de) received the B.E. and M.E. degrees from Northwestern Polytechnical University, China, in 2017 and 2020, respectively, and the Ph.D. degree from TUM in 2025. She is currently a postdoctoral researcher at TUM. Her research interests include remote sensing, vision-language models, foundation models, and geospatial AI.

\textbf{Shanwen Wang} (wangshanwen03@foxmail.com) received the M.Sc. degree from Chengdu University of Technology, China, in 2023. He is currently pursuing the Ph.D. degree at the City University of Macau. His research interests include remote sensing image processing and computer vision.

\textbf{Xin Sun} (xinsun@cityu.edu.mo) is a Professor with the Faculty of Data Science, City University of Macau. He received the B.S., M.Sc., and Ph.D. degrees from Jilin University, China. He was a Humboldt Research Fellow at the Technical University of Munich, Germany. His research interests include machine learning, remote sensing, and computer vision.

\textbf{Xiao Xiang Zhu} (xiaoxiang.zhu@tum.de) received the Master (M.Sc.) degree, her doctor of engineering (Dr.-Ing.) degree and her “Habilitation” in the field of signal processing from Technical University of Munich (TUM), Munich, Germany, in 2008, 2011 and 2013, respectively.
\par
She is the Chair Professor for Data Science in Earth Observation at Technical University of Munich (TUM) and was the founding Head of the Department ``EO Data Science'' at the Remote Sensing Technology Institute, German Aerospace Center (DLR). Since May 2020, she is the PI and director of the international future AI lab "AI4EO -- Artificial Intelligence for Earth Observation: Reasoning, Uncertainties, Ethics and Beyond", Munich, Germany. Since October 2020, she also serves as a Director of the Munich Data Science Institute (MDSI), TUM. From 2019 to 2022, Zhu has been a co-coordinator of the Munich Data Science Research School (www.mu-ds.de) and the head of the Helmholtz Artificial Intelligence -- Research Field ``Aeronautics, Space and Transport".  Prof. Zhu was a guest scientist or visiting professor at the Italian National Research Council (CNR-IREA), Naples, Italy, Fudan University, Shanghai, China, the University  of Tokyo, Tokyo, Japan and University of California, Los Angeles, United States in 2009, 2014, 2015 and 2016, respectively. She is currently a visiting AI professor at ESA's Phi-lab, Frascati, Italy. Her main research interests are remote sensing and Earth observation, signal processing, machine learning and data science, with their applications in tackling societal grand challenges, e.g. Global Urbanization, UN’s SDGs and Climate Change.

Dr. Zhu has been a member of young academy (Junge Akademie/Junges Kolleg) at the Berlin-Brandenburg Academy of Sciences and Humanities and the German National  Academy of Sciences Leopoldina and the Bavarian Academy of Sciences and Humanities. She is a Fellow of of the Academia Europaea (the Academy of Europe). She serves in the scientific advisory board in several research organizations, among others the German Research Center for Geosciences (GFZ, 2020-2023) and Potsdam Institute for Climate Impact Research (PIK). She is an associate Editor of IEEE Transactions on Geoscience and Remote Sensing, Pattern Recognition and served as the area editor responsible for special issues of IEEE Signal Processing Magazine (2021-2023). She is a Fellow of IEEE, AAIA, and ELLIS. 
\bibliographystyle{IEEEtran}
\bibliography{ref}

\end{document}